\documentclass[journal]{IEEEtran}

\usepackage{graphicx}%
\usepackage{booktabs}  
\usepackage{array}     
\usepackage{subcaption}
\usepackage{multirow}  
\usepackage{rotating}  

\usepackage{pdflscape} 
\usepackage{soul}
\usepackage{url}
\usepackage{geometry}  
\usepackage{cite}
\usepackage{amsmath,amssymb,amsfonts}%
\usepackage{amsthm}%
\usepackage{mathrsfs}%
\usepackage{textcomp}%
\usepackage{manyfoot}%
\usepackage{booktabs}%
\usepackage{algorithm}%
\usepackage{algorithmicx}%
\usepackage{algpseudocode}%
\usepackage{listings}%
\usepackage[table]{xcolor} 
\usepackage{tabularx}

\definecolor{codegreen}{rgb}{0,0.6,0}
\definecolor{codegray}{rgb}{0.5,0.5,0.5}
\definecolor{codepurple}{rgb}{0.58,0,0.82}
\definecolor{backcolour}{rgb}{0.95,0.95,0.92}
\definecolor{codeorange}{RGB}{250,100,0}

\newtheorem{theorem}{Theorem}
\newtheorem{proposition}{Proposition}%
\newtheorem{example}{Example}%
\newtheorem{remark}{Remark}%
\newtheorem{definition}{Definition}%

\begin{document}

\title{Bayesian Inference on Taste Expression} 

\author{Alessio Benavoli and Dario Azzimonti
\thanks{A. Benavoli is with the School of Computer Science and Statistics at Trinity College Dublin, Ireland, e-mail: \texttt{alessio.benavoli@tcd.ie}.}
\thanks{D. Azzimonti is with the  Dalle Molle Institute for Artificial Intelligence (IDSIA), USI-SUPSI, Lugano, Switzerland;  e-mail:\texttt{dario.azzimonti@idsia.ch}}}

\maketitle

\begin{abstract}
Modelling individual choice behaviour is fundamental in human–machine interaction, as effective collaboration relies on understanding how individuals evaluate and select among a finite set of alternatives. In this work, we develop a model to learn the choice functions of individuals from forced-choice data, that is, cases in which individuals are required to select one option from each presented choice set. We argue that this setting naturally leads to a Stochastic Choice Function (SCF), which can violate (stochastic) transitivity. Using a random-utility representation of SCFs, we derive a Bayesian model based on Gaussian processes to learn such SCFs from choice data. We demonstrate that our model is general and outperforms alternative models proposed in the literature, including neural-network-based approaches.

\end{abstract}


\section{Introduction}\label{sec1}
In Human-Machine interaction, effective collaboration relies on the ability of the `machine'  to understand how individuals evaluate their options when choosing among a finite set of alternatives. In classic decision theory, a core assumption is that the decisions of a rational individual are determined by an underlying preference relation represented by a utility function. This means that, when presented with several options, an individual is expected to select the option that gives them the highest utility. While this utility function cannot be directly observed, it can be reconstructed (learned) by analysing the individual's actual choices.

Based on the principle of utility maximisation, choice and preference experiments are usually conducted by asking participants to choose only one option from a provided set of alternatives. In these experimental designs and data collections, choice deferral (deciding not to choose) or choosing more than one option is generally not permitted (or, when allowed, is interpreted as indifference).
This data collection practice is common in economics, psychology, statistics, AI and machine learning -- data are collected under forced choices.

In practice, people's choices often deviate from utility maximisation. Empirical evidence \cite{tversky1981framing} shows that individuals frequently make different decisions in  identical situations. To an external observer, these choices may appear random.

To model this behaviour, individual choices are described using a \textit{Random Utility Model} (RUM).  RUMs \cite{luce2012individual,plackett1975analysis,thurstone2017law} explain randomness in the choices of individuals by assuming that, each time a choice is made, the individual draws a utility function from a set of candidates according to some probability distribution.
\textit{Additive RUMs}, the most common RUMs, add a random term to a deterministic utility; a behavioural interpretation explains the randomness with (approximate) \textit{indifference}. To see this, consider the limiting behaviour of these models: as the variance of the random term vanishes, they approach utility-maximisation and any residual randomness occurs exactly at cases of indifference \cite{luce1956semiorders}. 


However, an important driver of randomness in individual forced choices has not received sufficient attention: \textit{incomparability} (or \textit{indecisiveness}).
For an individual, the options in a set of choices may indeed be incomparable. This can occur because the person may have different preference orderings in mind.
Consider for instance an individual who is asked to express a preference (make a choice) between two cakes. In this case,  their preferences might depend on both taste (utility $u_1$) and visual appearance (utility $u_2$).
In a situation with competing utilities $u_1, u_2$, we may encounter cases of incomparability, such as
$$
\begin{aligned}
&u_1(\mathrm{cake~A})>u_1(\mathrm{cake~B}),\\
&u_2(\mathrm{cake~A})<u_2(\mathrm{cake~B}).
\end{aligned}
$$
In such a trade-off situation, when the items are effectively incomparable, if the individual is compelled to choose, they may choose randomly.

Traditional RUMs developed in economics have largely overlooked randomness stemming from incomparability. This is partly because such models were primarily designed to study product demand as the outcome of utility maximisation by a representative (``aggregate'') consumer, or by broad classes of consumers (e.g., grouped by age or occupation), with the aim of informing general policy.
However, modern recommendation and personalisation systems increasingly focus on individuals. Thus, incomparability in the choices of a single individual is the norm rather than the exception.

In this paper, we show that standard linear RUMs \cite{bradley1952rank,he2024moderate}, as well as previously proposed nonlinear RUMs based on Gaussian processes \cite{benavoli_2026,ChuGhahramani_preference2005,houlsby2011bayesian,chau2022learning,nguyen2021top,benavoli2023a} and neural networks \cite{bentz2000neural,sifringer2020enhancing,wang2020theory}, cannot adequately handle \textit{randomness arising from incomparability}, even though some of these models are, in principle, capable of doing so. 
We then develop a new Gaussian process model  that can explicitly accommodate this type of randomness.
Using both simulated data and a  recommendation-system dataset  \cite{mcauley2012learning} we show that our proposed model can deal accurately with cases of incomparability.



\section{Background and preliminary results}
\label{sec:backround}

Let $\mathcal{X}$ be some finite set of options and let $\mathcal{P}(\mathcal{X})$ be the power-set of  $\mathcal{X}$.

\begin{definition}
    A Stochastic Choice Function (SCF) is a map $P:\mathcal{X} \times \mathcal{P}(\mathcal{X})\setminus \{\emptyset\} \rightarrow [0,1]$
such that 
\begin{align}
\label{eq:P1}
\sum\limits_{{\bf x} \in A} P({\bf x},A)&=1 \text{ for every } A \in \mathcal{P}(\mathcal{X}) \setminus \{\emptyset\},\\
\label{eq:P2}
P({\bf y},A)&=0 \text{ for every } {\bf y} \in \mathcal{X}\backslash A.
\end{align}
\end{definition}
Intuitively, $P({\bf x},A)$ represents the probability that, an individual, called the Decision Maker (DM), chooses option ${\bf x} \in A$ when faced with the choice set $A$. Properties \eqref{eq:P1}--\eqref{eq:P2} guarantee that the DM always selects an option from $A$; that is, the stochastic choice function has support contained in $A$, where $A$ is specified by the second argument of the SCF, $P(\cdot,A)$, for every $A \in \mathcal{P}(\mathcal{X})$.

An interesting special case of SCF is the binary case, where $A = \{{\bf x},{\bf y}\}$. In this case, $P({\bf x}, \{{\bf x},{\bf y}\})$ denotes the probability that the DM prefers ${\bf x}$ to ${\bf y}$. It is generally assumed that $P({\bf x}, \{{\bf x},{\bf x}\})=1/2$. 
To model how a DM selects from a set of options, it is standard to assume that the  choices of the DM satisfy some minimal rationality criteria (see for instance \cite{he2024moderate}). For SCFs, we focus on two such criteria that are particularly intuitive and widely accepted in the literature.
The first one, \textit{regularity}, asserts that the probability that the DM chooses an item from a set of options is not larger the more options are available.

\begin{definition}[Regularity]
A SCF $P$ is regular if for all $A,B \in \mathcal{P}(\mathcal{X})$ such that $A \subset B$
    and $x \in A$ then $P({\bf x},B)\leq P({\bf x},A)$.
\end{definition}

The second axiom focuses on binary choice sets. 
\begin{definition}[Stochastic Transitivity]
A SCF $P$ is said to satisfy (moderate) stochastic transitivity  if $P({\bf x},\{{\bf x},{\bf y}\})\geq \frac{1}{2}$ and  $P({\bf y},\{{\bf y},{\bf z}\})\geq\frac{1}{2}$  imply  $P({\bf x},\{{\bf x},{\bf z}\})>\min\left(P({\bf x},\{{\bf x},{\bf y}\}),P({\bf y},\{{\bf y},{\bf z}\})\right)$ (or $P({\bf x},\{{\bf x},{\bf z}\})=P({\bf x},\{{\bf x},{\bf y}\})=P({\bf y},\{{\bf y},{\bf z}\})$) for all ${\bf x},{\bf y},{\bf z} \in \mathcal{X}$.
\end{definition}

RUMs commonly used in the literature define SCFs  satisfying regularity and stochastic transitivity. However, there are many SCFs of interest that do not satisfy regularity or stochastic transitivity. The main focus of this work is on learning SCFs from data without imposing stochastic transitivity. Thus, we work with SCFs that can be expressed in terms of random latent utility functions \cite{mcfadden1981econometric}.

\begin{theorem}[\cite{mcfadden1981econometric}]
\label{th:RT}
Let $P_*$ be defined as
\begin{equation}
\begin{aligned}
&P_*({\bf x},A)\\
&= F_*(\{u \in \mathcal{U}_*: u({\bf x})>u({\bf y})~~\forall {\bf y} \in A \setminus \{{\bf x}\}\}),
\end{aligned}
\label{eq:representation}
\end{equation}
  for $x \in A$ and $0$ otherwise, where  $\mathcal{U}_* \subseteq \mathbb{R}^{|\mathcal{X}|}$, some set  of  utility functions on $\mathcal{X}$, and  $F_*$ is a probability measure on $\mathcal{U}_*$. Assuming that $F_*(\{u \in \mathcal{U}_*: u({\bf x})=u({\bf y})\})=0$ for ${\bf x} \neq {\bf y}$,  
  then $P^*$ is a SCF and satisfies regularity.
\end{theorem}
Appendix \ref{supp:proofs} contains  the proofs of all results whose titles do not include a citation.

The extension to infinite $\mathcal{X}$ has been considered in \cite{evren2011multi}. The statement of Theorem~\ref{th:RT} is not limited to single utilities. In the next subsection we show that, by choosing appropriately $F^*$ and $U^*$, we recover several multiple utility models. The SCF in \eqref{eq:representation} always satisfies regularity, but it can violate stochastic transitivity.
Utility is ordinal: if every utility drawn from $F_*$ is transformed by the same strictly increasing function $g$, the SCF in \eqref{eq:representation} is unchanged 
because $u(\mathbf{x})>u(\mathbf{y})$ if and only if $g(u(\mathbf{x}))>g(u(\mathbf{y}))$. Thus, without assumptions on the distribution of the random utility, choice data identify utility at best up to a strictly increasing transformation. Once a parametric family for F* is chosen, as in Sec.~\ref{sec:BITE}, what can be identified is determined by the invariances of that family.


\section{Multiple-utility SCFs}
\label{sec:mult}

Consider $d$ utility functions $\tilde{\mathbf{u}}({\bf x}) =[\tilde{u}_1({\bf x}), \dots, \tilde{u}_d({\bf x})]^\top$ and assume that they represent the utilities the DM uses to compare options. The representation in   \eqref{eq:representation} requires a comparison between multivariate functions.
Two common techniques to resolve trade-offs between utilities used in the multi-objective optimisation literature \cite{Miettinen1998} are the minmax Chebyshev scalarization and the linear weighting method.

Chebyshev scalarization maps a multi-criteria preference problem into a single-objective minimization task relative to an ideal reference point, for example ${\bf x}$ is preferred to ${\bf y}$ if 
\begin{equation*}
    \max\limits_{k=1,\dots,d} \pi_k (z_k-\tilde{u}_k({\bf x})) <  \max\limits_{k=1,\dots,d} \pi_k (z_k-\tilde{u}_k({\bf y})),
\end{equation*}
for some vector of weights $\boldsymbol{\pi} = [\pi_1, \dots, \pi_d]^\top$, where $z_k = \max_{{\bf x}} \tilde{u}_k({\bf x})$ denotes the ideal optimum of $u_k$. If $\boldsymbol{\pi}$ is probability vector in the $d$-dimensional simplex $\Delta^{d-1}$, we can obtain a SCF as

\begin{align}
\nonumber
&  P_{CHEB}({\bf x},A) =\\
\label{eq:cheb}
&  \int \left( \prod_{{\bf y} \in A \setminus\{{\bf x}\}}I_{\left\{{\tiny\begin{array}{l}\max\limits_{k=1,\dots,d} \pi_k (z_k-\tilde{u}_k({\bf x}) )\\<  \max\limits_{k=1,\dots,d} \pi_k (z_k-\tilde{u}_k({\bf y}))\end{array}}\right\}}\right) dF(\boldsymbol{\pi}),
\end{align}
which is a direct special case of the representation in Theorem~\ref{th:RT}, where the space of utility functions is $\mathcal{U}_* = \{ u_{\boldsymbol{\pi}} : u_{\boldsymbol{\pi}}({\bf x}) = -\max_{k=1,\dots,d} \pi_k \left(z_k - \tilde{u}_k({\bf x})\right), \boldsymbol{\pi} \in \Delta^{d-1} \}$ and $F$ is a probability distribution over $\boldsymbol{\pi}$. 



Another standard way for resolving trade-offs between utilities is random linear weighting. In this model, ${\bf x}$ is chosen in $A$ if 
$$
\sum_{i=1}^d \pi_i \tilde{u}_i({\bf x}) > \max_{{\bf y} \in A \setminus \{{\bf x}\}} \sum_{i=1}^d \pi_i \tilde{u}_i({\bf y}),
$$
for some probability vector $\boldsymbol{\pi} = [\pi_1, \dots, \pi_d]^\top$ sampled from $\Delta^{d-1}$. This is an SCF  with 
\begin{align}
\nonumber
&P_{\mathrm{LINW}}({\bf x},A)=\\
\label{eq:LINW}
&  \int \left(\prod\limits_{{\bf y} \in A\backslash \{{\bf x}\}} I_{\left\{\sum_{i=1}^d \pi_i \tilde{u}_i({\bf x})>  \sum_{i=1}^d \pi_i \tilde{u}_i({\bf y})\right\}}\right) dF(\boldsymbol{\pi}).
\end{align}

This is also a direct special case of Theorem~\ref{th:RT}, where the space of utility functions is $\mathcal{U}_* = \{ u_{\boldsymbol{\pi}} : u_{\boldsymbol{\pi}}({\bf x}) = \boldsymbol{\pi}^T \tilde{\mathbf{u}}({\bf x}), \boldsymbol{\pi} \in \Delta^{d-1} \}$, the convex hull of $\mathbf{u}^*$, and $F$ is a probability distribution over $\boldsymbol{\pi}$.

For LINW, we can prove the following

\begin{theorem}
\label{th:Dirichlet}
Assume that $F(\boldsymbol{\pi})= \mathrm{Dirichlet}(\boldsymbol{\pi};s\boldsymbol{\theta})$   

where we have written the vector of parameters of the Dirichlet distribution 
$\boldsymbol{\alpha}=s\boldsymbol{\theta}$ with $s>0$, $\theta_i>0$ and $\mathbf{1}^\top \boldsymbol{\theta}=1$. Assume that $\tilde{u}_i({\bf x})-\tilde{u}_i({\bf y})\neq 0$ for all $i$ then, for small $s$ ($s \rightarrow 0$), 
\begin{equation}
    \label{eq:WheelSimple}
    P({\bf x},\{{\bf x},{\bf y}\}) \approx \sum_{i=1}^d \theta_i I_{\{\tilde{u}_i({\bf x})-\tilde{u}_i({\bf y})>0\}}.    
\end{equation}
For a large $s$ ($s \rightarrow \infty$), 
\begin{align}
    \label{eq:GaussNoise}
    &P({\bf x},\{{\bf x},{\bf y}\})\approx \\ \nonumber
    &\Phi\left(\frac{ \theta_1\Delta \tilde{u}_1({\bf x},{\bf y})+\dots+\theta_d \Delta \tilde{u}_d({\bf x},{\bf y})}{\sigma_{u,x,y}}\right),
\end{align}
where $\Delta \tilde{u}_i({\bf x},{\bf y})=\tilde{u}_i({\bf x})-\tilde{u}_i({\bf y})$ and
$$
\sigma^2_{u,x,y}=\boldsymbol{\Delta}^\top\Sigma  \boldsymbol{\Delta},
$$
where $\boldsymbol{\Delta}=[\Delta \tilde{u}_1({\bf x},{\bf y}),\dots \Delta \tilde{u}_d({\bf x},{\bf y})]^\top$,  $\Sigma_{ii}=\tfrac{\theta_i(1-\theta_i)}{s+1}$ and $\Sigma_{ij}=-\tfrac{\theta_i\theta_j}{s+1}$.
\end{theorem}

As $s \rightarrow 0$, the mass of the Dirichlet distribution concentrates  on the vertices of the simplex, with the k-th vertex  receiving probability $\theta_k$. In this case, extending the SCF to a generic set of choices $A$, leads to the \emph{WHEEL} model
\begin{equation}
 \label{eq:Pwheel}
P_{\mathrm{WHEEL}}({\bf x},A) =\sum_{i=1}^d  \theta_i \prod\limits_{{\bf y} \in A\setminus\{{\bf x}\}}I_{\{\tilde{u}_i({\bf x})-\tilde{u}_i({\bf y})>0\}}.
\end{equation}
This model assumes that the DM deals with incomparability by randomly selecting one of the utilities when making a choice. For this model $\mathcal{U}_* = \{ \tilde{u}_1, \ldots, \tilde{u}_d\}$ and $F_* = \sum_{i=1}^d \theta_i \delta_{\tilde{u}_i}$ is an atomic  distribution on $\mathcal{U}_*$. 
We refer to this model as \emph{WHEEL} because, when faced with incomparability across utility dimensions, the DM effectively ``spins a wheel'' and randomly selects a utility $u_i$ (with probability $\theta_i$) to determine the choice.
It is easy to show that the SCF $P_{\mathrm{WHEEL}}$ in general violates stochastic transitivity.


For $\theta_1 \rightarrow 1$, the WHEEL model becomes the deterministic argmax over the utility, i.e.
\begin{equation}
\label{eq:argmax}
P_{\mathrm{argmax}}({\bf x},A) = \prod\limits_{{\bf y} \in A\setminus\{{\bf x}\}}I_{\{\tilde{u}_1({\bf x})-\tilde{u}_1({\bf y})>0\}}. 
\end{equation}


The other case in Theorem~\ref{th:Dirichlet} (large $s$), leads to 
\begin{equation*}
    P({\bf x}, \{{\bf x},{\bf y}\}) \approx  \Phi\left(\dfrac{\boldsymbol{\theta}^T\Delta \tilde{\mathbf{u}}({\bf x},{\bf y})}{\sigma_{u,x,y}}\right).
\end{equation*}
By defining $\bar{u} = \boldsymbol{\theta}^T \tilde{\mathbf{u}}$, 
this becomes a special case of the  \textit{Moderate Utility Model} (MUM) \cite{he2024moderate}, which represents binary choices as
\begin{equation}
\label{eq:MUM}
P_{\mathrm{MUM}}({\bf x},\{{\bf x},{\bf y}\}) = \Psi\left(\frac{\bar{u}({\bf x})-\bar{u}({\bf y})}{d({\bf x},{\bf y})}\right), 
\end{equation}
where $\Psi = \Phi$ 
and $d({\bf x},{\bf y}) = \sigma_{u,{\bf x}, {\bf y}} = || \Sigma^{1/2} \boldsymbol{\Delta} \tilde{\mathbf{u}}({\bf x}, {\bf y})||$. $d({\bf x},{\bf y})$ is a metric on $\mathcal{X}$ provided no difference $\tilde{\mathbf{u}}({\bf x})-\tilde{\mathbf{u}}({\bf y})$ is zero or proportional to $\bf 1$.

\begin{proposition}[\hspace{-0.05mm}\cite{he2024moderate}] A SCF is a MUM if and only if it satisfies stochastic transitivity.
\end{proposition}

A weaker model than MUM, called WUM, is obtained by only requiring $d({\bf x},{\bf y})$ to be a semimetric. One can prove \cite{he2024moderate} that a SCF is a WUM if and only if it satisfies weak transitivity ($P({\bf x},\{{\bf x},{\bf y}\})\geq \frac{1}{2}$ and  $P({\bf y},\{{\bf y},{\bf z}\})\geq\frac{1}{2}$  imply that $P({\bf x},\{{\bf x},{\bf z}\})\geq \frac{1}{2}$).

A related family of models exchanges the probit with a logit transformation leading to a finite mixture of multinomial-logit components. This family includes \textit{Latent Class Multinomial Logit Model} (LCMNL) \cite{greene2003latent}, where utilities are linear and  mixDeepMNL~\cite{aouad2022representing}, that uses neural networks to represent nonlinear utilities. This family defines the \textit{mixed-logit} SCF
\begin{equation}
\label{eq:mixedlogit}
\begin{aligned}
P_{\mathrm{mix}}({\bf x},A)=&\sum_{i=1}^{d}\theta_i\,\frac{e^{\tilde{u}_i({\bf x})}}{\sum_{{\bf x}'\in A}e^{\tilde{u}_i({\bf x}')}},\\ &\qquad \theta_i\ge 0, \textstyle\sum_i\theta_i=1,
\end{aligned}
\end{equation}
In the binary case this reduces to $P_{\mathrm{mix}}({\bf x},\{{\bf x},{\bf y}\})=\sum_i\theta_i\,\sigma\!\big(\tilde{u}_i({\bf x})-\tilde{u}_i({\bf y})\big)$, with $\sigma$ the logistic function.

\begin{proposition}
\label{prop:intransitivityWHEEL}
There exist $d=3$, weights $\boldsymbol{\theta}=(\tfrac13,\tfrac13,\tfrac13)$, and utilities $u_1,u_2,u_3$ such that $P_{\mathrm{mix}}$ and $P_{\mathrm{WHEEL}}$ violate weak (and so moderate) stochastic transitivity. Consequently, the mixed-logit (and hence LCMNL and mixDeepMNL) and the WHEEL families are not representationally restricted to stochastically transitive SCFs.
\label{prop:stochTransitivity}
\end{proposition}


For $d=1$, the model in \eqref{eq:mixedlogit} reduces to the \textit{multinomial logit model} (MNL) \cite{mcfadden1974}, which is widely applied in discrete choice modelling:
\begin{equation}
\label{eq:MNL}
P_{\mathrm{MNL}}({\bf x},A) = \frac{e^{\tilde{u}({\bf x})}}{\sum_{{\bf x}' \in A} e^{\tilde{u}({\bf x}')}}.
\end{equation}
Note that in the binary case, i.e., when \( |A| = 2 \), the MNL model reduces to the \textit{Bradley-Terry} \cite{bradley1952rank} model, which is commonly used in preference modelling. It is also important to note that \eqref{eq:MNL} corresponds to the \textit{softmax likelihood},  used in classification tasks, as the likelihood in multi-class classification can be modelled as a stochastic choice function between class labels. It is straightforward to show the following.
\begin{proposition}
\label{prop:MNL}
    The SCF $P_{\mathrm{MNL}}$ satisfies both regularity and stochastic transitivity.
\end{proposition}

The $P_{\mathrm{MNL}}$ is a special case of \textit{Additive RUM} (ARUM) models, in which it is assumed that DM makes choices based on a noisy utility functions $\tilde{u}'({\bf z})=\tilde{u}({\bf z})+\epsilon_z$, where the noises $\epsilon_z$ have zero mean and are independent. This leads to the SCF:

\begin{equation}
\label{eq:ARUM}
\begin{aligned}
&P_{\mathrm{ARUM}}({\bf x},A)\\
&= \int\prod\limits_{y \in A\backslash \{x\}} I_{\{\tilde{u}({\bf x})+\epsilon_x>\tilde{u}({\bf y})+\epsilon_y\}} \prod_{{\bf z} \in A}dG_{E_z}(\epsilon_z). 
\end{aligned}
\end{equation}
When $G_{E_z}$ is the Gumbel distribution (its probability density function is $dG_{E_z}(\epsilon_z)=e^{-\epsilon_z }e^{-e^{-\epsilon_z}}d\epsilon_z$), then \eqref{eq:ARUM} reduces to \eqref{eq:MNL}, as shown in \cite{yellott1977relationship}.  
For ARUM, we can prove the following result.

\begin{proposition}
\label{prop:ARUM}
If the noises are identically distributed and the distribution of $\epsilon_x-\epsilon_y$ is symmetric around its mean for each ${\bf x},{\bf y} \in \mathcal{X}$, then $P_{\mathrm{ARUM}}$ satisfies stochastic transitivity and regularity.
\end{proposition}




\begin{remark}
From \eqref{eq:MUM} and \eqref{eq:ARUM} with Prop.~\ref{prop:ARUM}, it is evident that both MUM and ARUM capture \textit{randomness due to indifference}. Indeed, in both models, the probability of choosing $\mathbf{x}$ approaches $1$ when $\tilde{u}(\mathbf{x}) \gg \tilde{u}(\mathbf{y})$ and approaches $1/2$ as $\tilde{u}(\mathbf{x})$ and $\tilde{u}(\mathbf{y})$ become nearly equal (indifference). By contrast, in the multiple-utility setting ($d > 1$), models such as WHEEL capture \textit{randomness due to incomparability}. As \eqref{eq:Pwheel} shows, when all $d$ utilities agree on $\mathbf{x}$ (so there is no trade-off), $P_{\mathrm{WHEEL}}(\mathbf{x}, A)=1$ and the choice is deterministic. This probability decreases (and so the randomness increases) as the trade-off increases.
\end{remark}\vspace{-0.3cm}

\section{BITE: Bayesian Inference on Taste Expression}
\label{sec:BITE}
In the previous section, we provided instances of multi-utility SCFs that are special cases of the general representation model in Theorem~\ref{th:RT}. Here we develop BITE, \emph{Bayesian Inference on Taste Expression}, a statistical model based on the representation in Theorem~\ref{th:RT}.  We start by defining a flexible SCF. Fix $v$ utility functions $\tilde u_1,\dots,\tilde u_v$ and weights $\boldsymbol{\theta}\in\Delta^{v-1}$. The BITE SCF is the instance of Theorem~\ref{th:RT} with the Gaussian-Mixture-Measure (GMM)
\begin{equation}
\label{eq:GMM}
F=\sum_{k=1}^v\theta_k\,\mathcal N(\tilde u_k,\, \sigma_k^2 I_r).
\end{equation}
We denote the number of utilities by $v$ rather than $d$ to emphasize that  is a model hyperparameter.
$F$ is continuous, so the zero-tie condition holds and it is a valid SCF. 
From Theorem \ref{th:RT} with $F_*$ equal to \eqref{eq:GMM}, we obtain \textit{the mixture of probit} SCF:
\begin{align}
\label{eq:SCF_bite} \nonumber
  &P_v({\bf x},A) = \sum_{k=1}^v\theta_k\!  
  \int_{\mathbb{R}^r} \left( \prod_{{\bf y} \in A \setminus \{{\bf x}\}} I_{\{u_k({\bf x}) > u_k({\bf y})\}} \right) \\
   \nonumber
&\qquad  \mathcal{N}(u_k; \tilde{u}_k, \sigma_k^2 I_r) \, du_k  \\ \nonumber
&= \sum_{k=1}^v\theta_k\!\int_{-\infty}^{\infty} \left( \prod_{{\bf y} \in A \setminus \{{\bf x}\}} \Phi\left( \frac{t - \tilde{u}_k({\bf y})}{\sigma_k} \right)\right) \\
&\qquad  \frac{1}{\sigma_k} \phi\left( \frac{t - \tilde{u}_k({\bf x})}{\sigma_k} \right) dt,
\end{align}
where $\phi$ and $\Phi$ are, respectively, the PDF and CDF of the standard Gaussian distribution. Because the integral above is w.r.t.\ a univariate Gaussian density, it can be efficiently approximated using Gauss–Hermite quadrature. However, for the special case  $|A| = 2$,  the SCF reduces to:
\begin{equation}
\label{eq:ourlike2_binary_closed0}
\begin{aligned}
P_v({\bf x},\{{\bf x},{\bf y}\})=  \sum_{k=1}^v \theta_k \, \Phi\left( \frac{\tilde{u}_k({\bf x}) - \tilde{u}_k({\bf y})}{\sqrt{2}\sigma_k} \right).
\end{aligned}
\end{equation}

We can then note that: (1)
with one component ($v=1$), the model  is a single-utility ARUM, modelling randomness from indifference \cite{thurstone2017law}; (2) 
  with $v>1$ components and $\sigma_k \to 0$, the model reduces to WHEEL \eqref{eq:Pwheel} along with its intransitivity (Prop.~\ref{prop:intransitivityWHEEL}).  More in general we can prove:

\begin{theorem}[Universal Representation Theorem]
\label{th:universal_representation}
Let $P_*$ be an SCF generated by a target  Borel probability measure  $F_*$ on $\mathcal{U}_* = \mathbb{R}^r$ according to Theorem~\ref{th:RT}, where $r = |\mathcal{X}|$. Then, for any $\epsilon > 0$, there exists a sufficiently large number of mixture components $v \in \mathbb{N}$, utility functions $\{\tilde{u}_1, \dots, \tilde{u}_v\}$ and variances $\{\sigma^2_i\}_{i=1}^v$ such that the BITE choice probability $P_v({\bf x}, A)$ satisfies:
\begin{equation}
|P_v({\bf x}, A) - P_*({\bf x}, A)| < \epsilon, ~~\forall {\bf x} \in A, \, A \subseteq \mathcal{X}.
\end{equation}
\end{theorem}
Choosing $F$ as in \eqref{eq:GMM} allows us to approximate any SCF of the form described in Theorem~\ref{th:RT}. Given this universality property for the SCF in \eqref{eq:SCF_bite}, we now show how to learn the model from data.
\subsection{Learning the utility functions}
Consider a vector of objects $X=[{\bf x}_1,{\bf x}_2,\dots,{\bf x}_r]^\top$ such that $x_i \in \mathcal{X}$ for all $i=1,\dots,r$. We denote the training set of $m$ choices as
$\mathcal{D}_m=\{({\bf x}_{i_c},A_{c}): ~c=1,\dots,m\}$, where ${\bf x}_{i_c} \in A_{c} \subseteq X$ so that $i_c \in\{1,2,\dots,r\}$ for each $c = 1,\dots,m$. We only observe the DM's choices; the underlying utilities drawn from $F=\sum_{k=1}^v\theta_k\,\mathcal N(\tilde u_k,\, \sigma_k^2 I_r)$ are latent. 



Assuming choices are independent, the likelihood of dataset $\mathcal{D}_m$ given the parameters $\boldsymbol{\theta}$ and $\{\tilde{u}_k, \sigma_k^2\}_{k=1}^v$ is therefore:
\begin{equation}
\label{eq:ourlike2}
\begin{aligned}
&P(\mathcal{D}_m \mid \tilde{u}_1, \dots, \tilde{u}_v, \sigma_1^2,\dots,\sigma_v^2,\boldsymbol{\theta}) = \prod_{c=1}^m P({\bf x}_{i_c}, A_c) \\
&= \prod_{c=1}^m \sum_{k=1}^v \theta_k \int_{-\infty}^{\infty} \left( \prod_{{\bf y} \in A_c \setminus \{{\bf x}_{i_c}\}} \Phi\left( \frac{t - \tilde{u}_k({\bf y})}{\sigma_k} \right) \right) \\
&\qquad  \frac{1}{\sigma_k} \phi\left( \frac{t - \tilde{u}_k({\bf x}_{i_c})}{\sigma_k} \right) dt.
\end{aligned}
\end{equation}

Because the unknown utilities $\tilde{u}_k$ are functions, we model each of them using an independent Gaussian Process (GP) prior. Modelling utilities via a GP offers a distinct advantage over neural networks: rather than parameterising utilities through hundreds of nonlinear weights that must be inferred from observed choices, a GP defines a prior directly over the function space:
\begin{equation}
p(\tilde{u}_1,\dots,\tilde{u}_v) = \prod_{i=1}^v \mathcal{GP}\left(\tilde{u}_i; \mathbf{0},\, k_i(\cdot, \cdot)\right).
\label{eq:GPprior}
\end{equation}
We assume that each GP prior has a zero mean function and an  Automatic Relevance Determination (ARD) Squared Exponential  kernel. The SE-ARD kernel for component $i$ between feature vectors ${\bf x}, {\bf y} \in \mathcal{X} \subset \mathbb{R}^D$ is defined as:
\begin{equation}
k_i({\bf x}, {\bf y}) = \varsigma_i^2 \exp\left( -\frac{1}{2} \sum_{\kappa=1}^D \frac{({\bf x}_d - {\bf y}_d)^2}{\ell_{i,\kappa}^2} \right),
\end{equation}
with output variance parameter $\varsigma_i^2$ and feature-specific length-scales $\ell_{i,\kappa} > 0$ for $\kappa = 1, \dots, D$. Note that the utility noise variance $\sigma_i^2$ in Eq.~\eqref{eq:ourlike2} and the GP scale parameter $\varsigma_i^2$ are not jointly identifiable in choice models. Scaling both $\tilde{u}_i$ and $\sigma_i$ by a common factor leaves the choice probabilities invariant. To eliminate this scale indeterminacy, we fix the latent noise variance to $\sigma_i^2 = 1$ for all components $i = 1, \dots, v$ without loss of generality.\footnote{Each Gaussian component is invariant under affine maps, thus remains a Gaussian. Fixing $\sigma_i=1$ removes the scale; location does not affect the SCF. 
Hence, for $v=1$, $\tilde{u}$ is identified up to a constant, for $v>1$ the individual components and $\theta$ are not identified in general, only the SCF.}

Therefore, besides  the parameters $\boldsymbol{\theta}$, the utility functions $\tilde{u}_i$ are the only unknowns in the GMM in \eqref{eq:GMM} (and in the likelihood \eqref{eq:ourlike2})  and we model these functions using independent GPs.


Summarising, the joint distribution of data and latent utilities is given by:
\begin{equation}
\begin{aligned}
&p(\mathcal{D}_m, \tilde{u}_1, \dots, \tilde{u}_v \mid \boldsymbol{\theta},\boldsymbol{\Psi}) \\
\label{eq:joint}
&= \left( \prod_{j=1}^v p(\tilde{u}_j \mid \boldsymbol{\Psi}) \right) P(\mathcal{D}_m \mid \tilde{u}_1, \dots, \tilde{u}_v, \boldsymbol{\theta}).
\end{aligned}
\end{equation}
The hyperparameters of this model are the mixing proportions $\boldsymbol{\theta} = (\theta_1,\dots,\theta_v)$ and the GP covariance parameters $\boldsymbol{\Psi} = \{\varsigma_j^2, \{\ell_{j,\kappa}\}_{\kappa=1}^D\}_{j=1}^v$. We refer to the overall learning framework as BITE. \vspace{-0.5cm}


\subsection{Numeric approximation of the posterior}

In the Bayesian setting, given the joint in Equation \eqref{eq:joint}, our goal is to learn the posterior $p(\tilde{u}_1,\dots,\tilde{u}_v \mid \mathcal{D}_m, \boldsymbol{\theta},\boldsymbol{\Psi})$. This distribution is intractable, thus we resort to variational inference by introducing a variational distribution over the latent utilities evaluated at $X$:
$q\left(\tilde{u}_1(X), \dots, \tilde{u}_v(X)\right) = \mathcal{N}(\boldsymbol{\mu}, \boldsymbol{\Sigma})$, 
which is a multivariate normal distribution whose mean vector $\boldsymbol{\mu}$ and covariance matrix $\boldsymbol{\Sigma}$ serve as variational parameters. These parameters are optimised jointly with the model hyperparameters $\boldsymbol{\theta}$ and kernel parameters by maximising the evidence lower bound. We use the standard variational inference for GPs and the implementation in \cite{gardner2018gpytorch}. 
The posterior allows us to predict the DM's choice of an item ${\bf x}^* \in A^*$ on a new choice set $A^*$ via the predictive posterior
\begin{equation}
\label{eq:predict}
\begin{aligned}
&P({\bf x}^* \mid A^*, \mathcal{D}_m, \boldsymbol{\theta},\boldsymbol{\Psi}) \\
&= \int \Big[ \sum_{k=1}^v \theta_k \int_{-\infty}^{\infty} \Big( \prod_{{\bf y} \in A^* \setminus \{{\bf x}^*\}} \Phi\left( t - \tilde{u}_k({\bf y}) \right) \Big) \\
&  \phi\left( t - \tilde{u}_k({\bf x}^*) \right) dt \Big] p(\tilde{u}_1,\dots,\tilde{u}_v \mid \mathcal{D}_m, \boldsymbol{\theta},\boldsymbol{\Psi}) \, \prod_{i=1}^vd\tilde{u}_i.
\end{aligned}
\end{equation}

In the numerical experiments, we set $v = 10$, which we consider sufficiently large to capture the underlying complexity of human preferences. As shown in the following example, BITE inherently performs automatic model selection. 
Furthermore, in Section \ref{sec:experiments}, we include an ablation study to systematically evaluate the sensitivity of model performance to variations in $v$.

\begin{example} Consider a synthetic example in which preferences are generated using two SCFs. The first is the SCF in \eqref{eq:MNL}. Fig.~\ref{fig:ex21} shows the true utility we selected, $u(x)=0.5 N(x;0.35,0.03)+0.5 N(x;0.65,0.03)$. The second is a WHEEL SCF with $d=2$ and $\theta_1=1/2$. As true utilities we selected $u_1(x)=N(x;0.35,0.03)$ and $u_2(x)=N(x;0.65,0.03)$, shown in Fig.~\ref{fig:ex22}. The first SCF thus simulates randomness due to indifference, whereas the second simulates randomness due to incomparability. We sampled $100$ values of $x$ at random from $[0,1]$, selected $5000$ random binary subsets $A_i$ of these $x$s, and generated preferences under both SCFs. 

We fit BITE to these two preference datasets under two settings: BITE($v=1$) and BITE($v=10$). Figures~\ref{fig:ex23} and~\ref{fig:ex24} show the utilities estimated by BITE($v=1$), i.e. the posterior mean and 95\% credible interval. BITE($v=1$) recovers the utility for the first SCF but not for the second (Fig.\ \ref{fig:ex24}). This is because BITE($v=1$) can only model randomness due to indifference. In Fig.~\ref{fig:ex24}, it incorrectly estimates a utility that peaks at $x=0.5$, with a wide credible interval indicating large uncertainty.
Figures~\ref{fig:ex25} and~\ref{fig:ex26} show $F$ at each $x$, estimated by BITE with $v=10$ utilities and represented as a GMM. 
Although BITE has ten components available, the fit uses one effective component for the data generated by a single utility (Fig.~\ref{fig:ex25}) and two for the data generated by two utilities (Fig.~\ref{fig:ex26}), whose maxima lie at $x = 0.35$ and $x = 0.65$, as in the true utilities. The mixture components are not identified from choice data in general, so the components shown are those selected by the fitted model. Their number, however, matches the smallest number of components that can represent each SCF. Because $\sigma_k = 1$, the vertical scale in Figs.~\ref{fig:ex23}-\ref{fig:ex26} is meaningful up to a multiplicative constant.


\begin{figure*}[hbt!]
  \centering
   \begin{subfigure}{.32\linewidth}
    \centering
    \includegraphics[width=\linewidth]{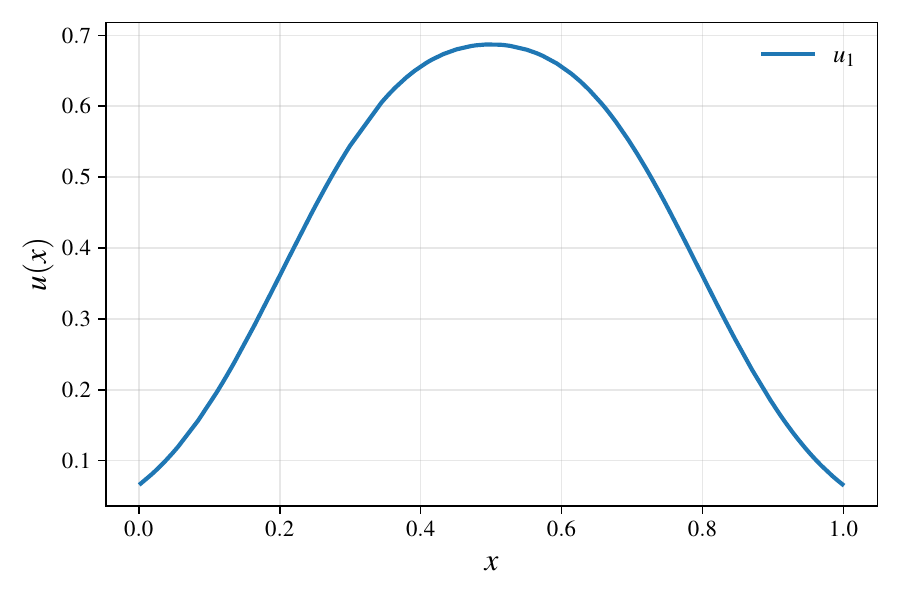}
\caption{One latent utility}
    \label{fig:ex21}
  \end{subfigure}%
  \hfill
  \begin{subfigure}{.32\linewidth}
    \centering
    \includegraphics[width=\linewidth]{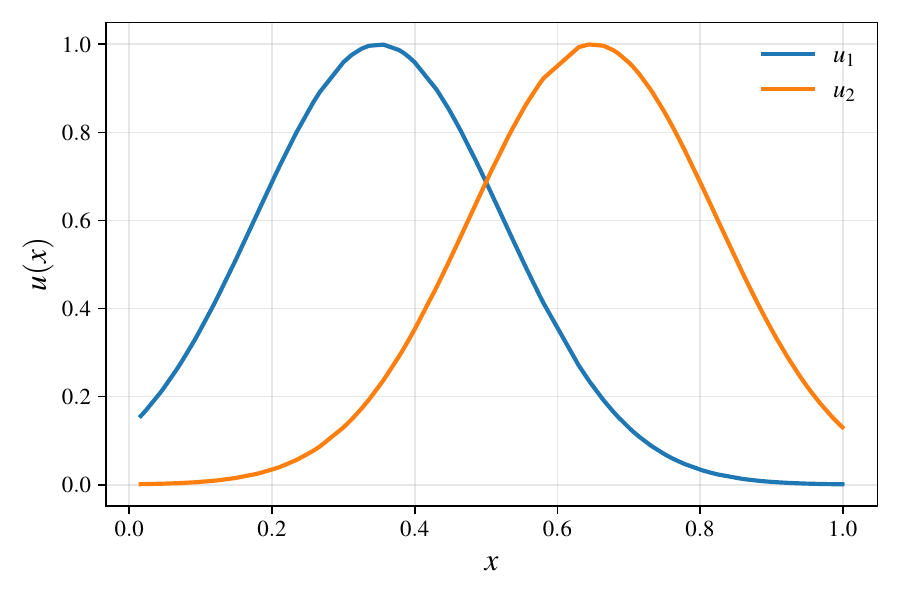}
\caption{Two latent utilities}
    \label{fig:ex22}
  \end{subfigure}
     \begin{subfigure}{.32\linewidth}
    \centering
    \includegraphics[width=\linewidth]{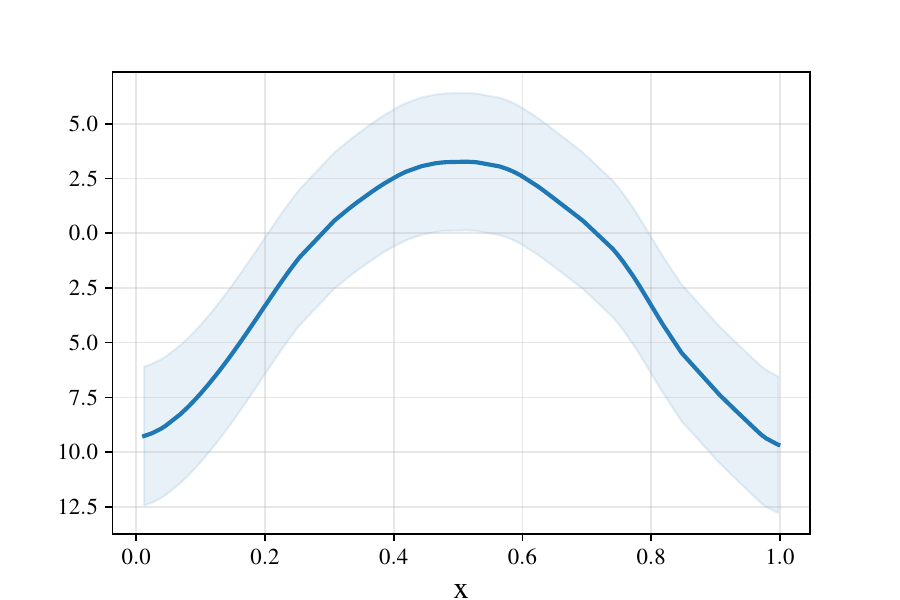}
\caption{BITE with $v=1$}
    \label{fig:ex23}
  \end{subfigure}%
  \hfill
  \begin{subfigure}{.32\linewidth}
    \centering
    \includegraphics[width=\linewidth]{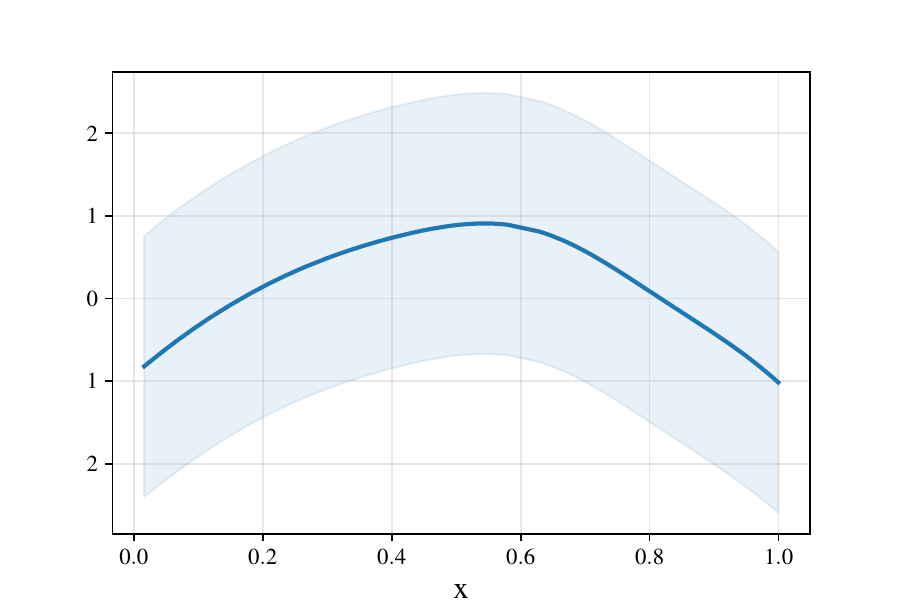}
\caption{BITE with $v=1$}
    \label{fig:ex24}
  \end{subfigure}
  \begin{subfigure}{.32\linewidth}
    \centering
 \includegraphics[width=\linewidth]{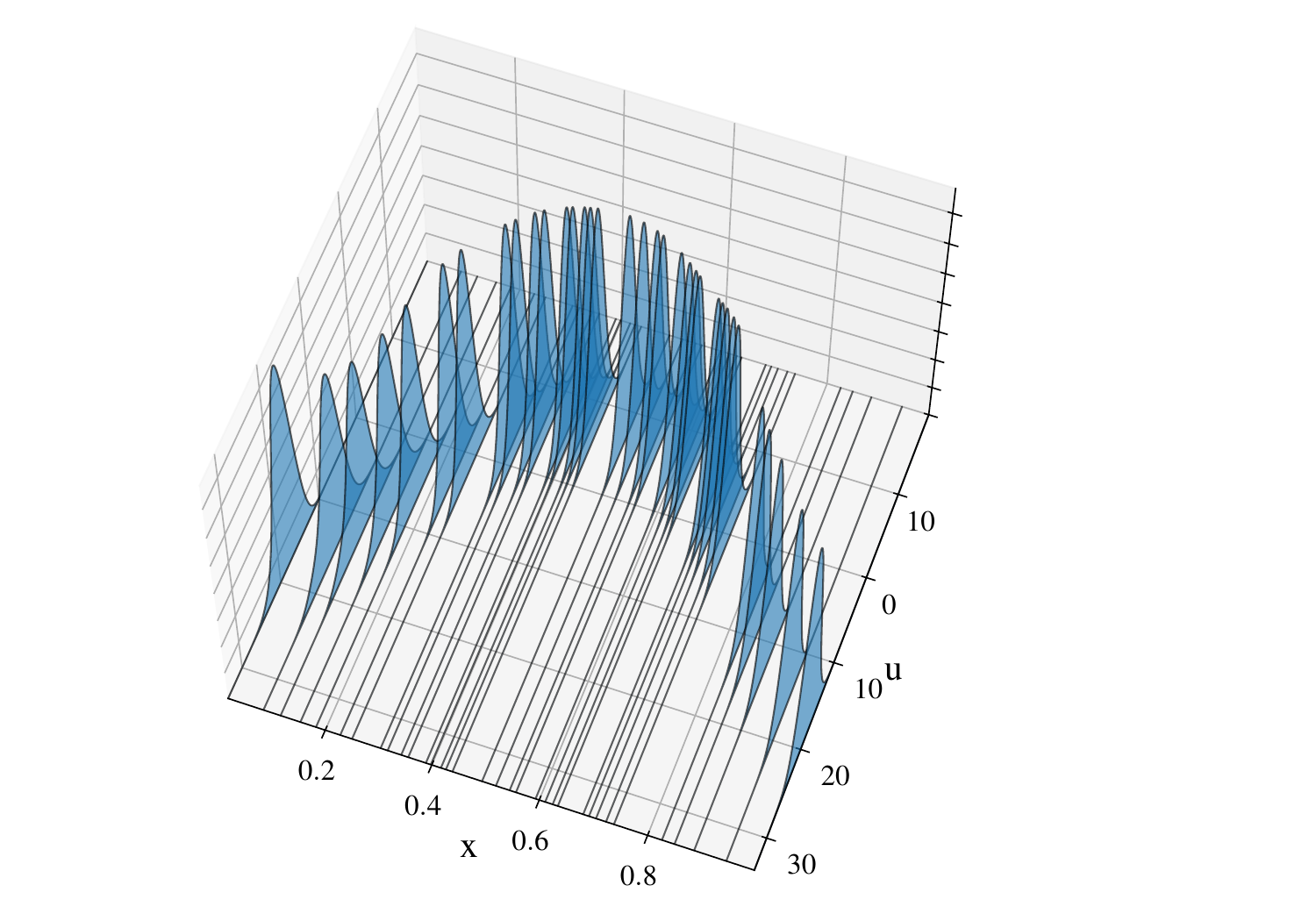}
\caption{BITE with $v=10$}
    \label{fig:ex25}
  \end{subfigure}%
  \hfill
  \begin{subfigure}{.32\linewidth}
    \centering
     \includegraphics[width=\linewidth]{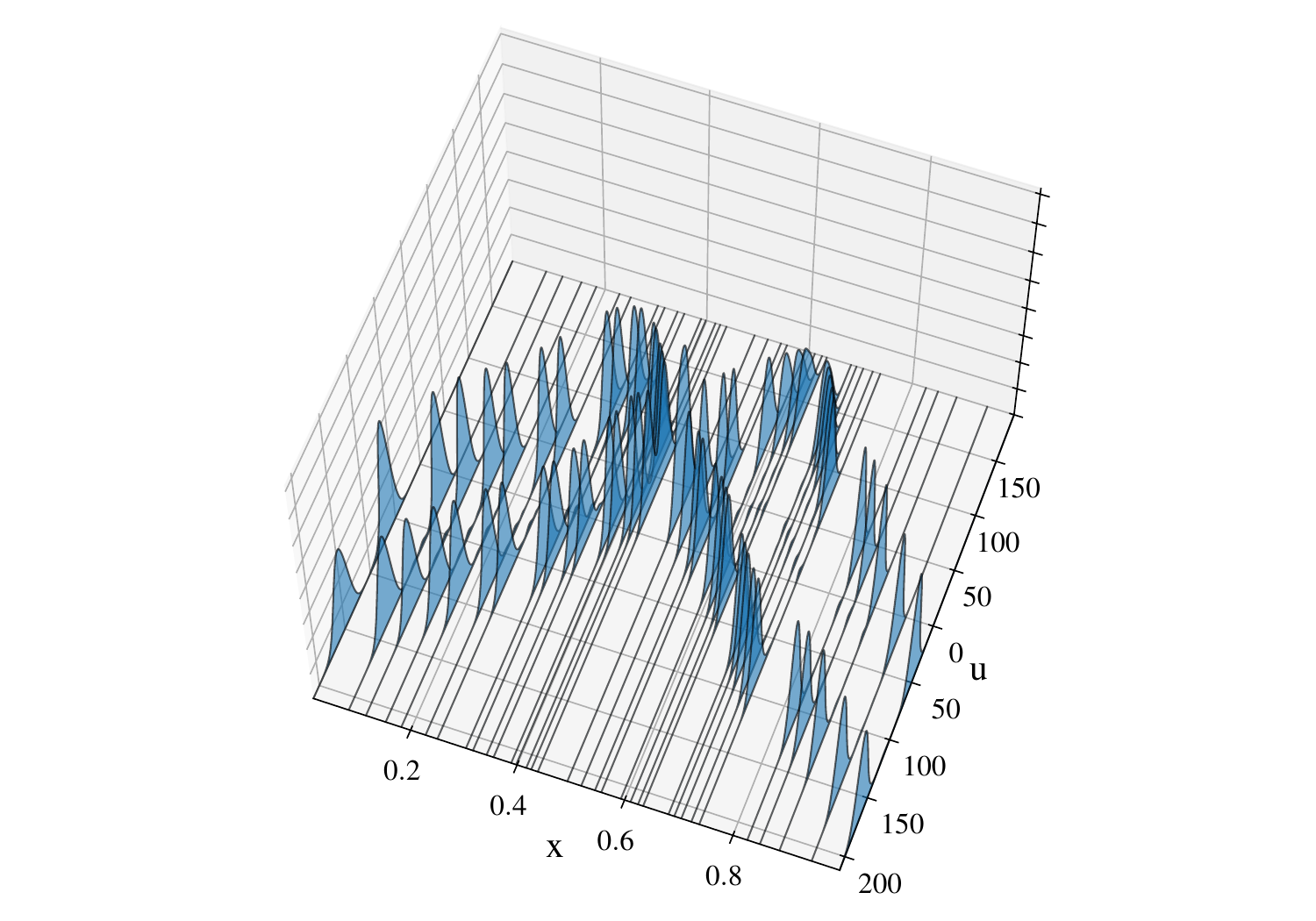}
\caption{BITE with $v=10$}
    \label{fig:ex26}
  \end{subfigure}
  \vspace{-0.5em} 
  \caption{Panels (a), (b) show the true utility function(s); Panels (c), (d) show the estimated utility and 95\% credible interval for BITE($v=1$); Panels (e) and (f) show the GMM estimated by BITE($v=10$).}
  \label{fig:test}
\end{figure*}
\end{example}


\section{Numerical experiments}
\label{sec:experiments}
Our goal is to compare the model proposed in the previous section, \textit{BITE}, with state-of-the-art models developed in the literature. In particular, we will focus on binary SCF  and on the following models.
\begin{itemize}
    \item \textit{MNL} \cite{mcfadden1981econometric}: standard multinomial logit model in \eqref{eq:MNL} with linear utility, that is $u({\bf x})=\boldsymbol{\beta}^\top {\bf x}$;
    \item \textit{LCMNL} \cite{greene2003latent}: latent-class multinomial logit model with  $v$ linear utilities $u_i({\bf x})=\boldsymbol{\beta}_i^\top {\bf x}$, whose  SCF is
    $P_{\mathrm{LCMNL}}({\bf x} \succ {\bf x}') =\sum_{i=1}^v 
    \omega_i({\bf z}) \frac{e^{u_i(\bf{x})}}{\sum_{\bf{x}' \in A} e^{u_i(\bf{x}')}}$, where $\omega_i({\bf z})$ is a weight depending on the covariates of the individual who makes the decision.
    \item  \textit{DeepMNL} \cite{bentz2000neural}: multinomial logit model in \eqref{eq:MNL} with NN utility, that is $u({\bf x})= \mathrm{NN}({\bf x},{\bf z})$;
\item \textit{mixDeepMNL} \cite{aouad2022representing}:  mixture or latent-class extension of DeepMNL combining $v$ neural network utility functions $u_i({\bf x}) = \mathrm{NN}_i({\bf x}, {\bf z})$, that is $P_{\mathrm{mixDeepMNL}} = \sum_{i=1}^v \omega_i({\bf z}) \frac{e^{u_i(\bf{x})}}{\sum_{\bf{x}' \in A} e^{u_i(\bf{x}')}}$;
    \item \textit{RUMnet} \cite{aouad2022representing}: models the random utility directly as
\(u({\bf x},\boldsymbol{\epsilon}_x({\bf x}),{\bf z},\boldsymbol{\epsilon}_z({\bf z}))\), where \(\boldsymbol{\epsilon}_x({\bf x})\) and \(\boldsymbol{\epsilon}_z({\bf z})\) are random-utility noise terms. The function $u$ is parameterised by a neural network. The noise terms are approximated using $k$ finite samples each; these sampled noise-functions are deterministic functions of the inputs so they are also represented using neural networks.\footnote{ RUMnet is a continuous mixed multinomial logit (MMNL) model that generalises the linear-utility MMNL \cite{mcfadden2000mixed}.}
    \item \textit{GPprobit} \cite{ChuGhahramani_preference2005,benavoli_2026}: standard  probit model with a single non-linear utility learned through Bayesian variational inference assuming a GP prior on the utility (equiv.\ to BITE($v=1$)).
\end{itemize}
In the following experiments, because we focus on learning the SCF for a single individual, we treat the individual covariates ${\bf z}$ as constant.
Although this setting differs from the context in which LCMNL, DeepMNL, MixDeepMNL and RUMnet were originally derived (modelling a broad class of consumers), the models remain valid. Observe that, LCMNL, MixDeepMNL and RUMnet are theoretically capable of capturing randomness arising from incomparability, even for a single user.

For LCMNL, following \cite{greene2003latent}, we select the number of latent classes $v$ with the Bayesian Information Criterion, considering candidates with $v\in\{2,\dots,10\}$.
For DeepMNL, mixDeepMNL, and RUMnet, we follow the model selection procedure of \cite{aouad2022representing}: we train multiple architectures (as in \cite{aouad2022representing}) for each model and select the configuration with the lowest validation loss. The validation dataset is 10\% of the training data.  For mixDeepMNL, we consider two values of the hyperparameter $v\in\{6,10\}$ and select the configuration with the lowest validation loss. For GPprobit, we use a SE-ARD kernel. For BITE, we use $v=10$ in all the simulations and a SE-ARD kernel for each GP.

\subsection{Indifference versus Incomparability}
In this section, we compare the performance of the above choice models in predicting the choice of an individual under single-utility (where noise in the SCF is due to indifference)  and multi-utility scenarios (where noise in the SCF is due to incomparability). We simulate an individual tasked with expressing preferences between different items. These preferences are based on the assessment of output metrics that often involve trade-offs. In particular, we consider four real datasets used in multiple regression, AM, Jura, Slump, and Vehicle, and a synthetic one (the one in Figure \ref{fig:ex22}).
Each dataset comprises multi-dimensional inputs (covariates) $\mathbf{x} \in \mathbb{R}^{D}$ and multiple outputs $\mathbf{y} \in \mathbb{R}^{n_u}$. We use these datasets to generate preference relations between inputs (e.g., $\mathbf{x}_i \succ \mathbf{x}_j$) by treating the output variables as utility values of the inputs, that is, we define $u_d(\mathbf{x}_i):=\bar{y}_{id}$ for $d = 1, \dots, n_u$, where $\bar{\bf y}$ are the  output variables  standardised to zero mean and unit variance (in this way all the outputs have the same scale). We consider four scenarios for constructing these preferences:

\textbf{Scenario 1} assumes that the individual relies on a single utility dimension (i.e., one output variable) to express their preferences. To construct $N_p$ preference pairs $(\mathbf{x}_i, \mathbf{x}_j)$, we randomly select input pairs and compare their utility values $u_d(\mathbf{x}_i) = \bar{y}_{id}$ versus $u_d(\mathbf{x}_j) = \bar{y}_{jd}$ along a fixed outcome dimension $d$. Specifically, for each selected pair $(\mathbf{x}_i, \mathbf{x}_j)$, we generate the preference $\mathbf{x}_i \succ \mathbf{x}_j$ with probability
$$
\Pr(\mathbf{x}_i \succ \mathbf{x}_j) = \frac{1}{1 + e^{-\frac{u_d(\mathbf{x}_i) - u_d(\mathbf{x}_j)}{\sigma}}},
$$
for a fixed dimension $d$, where $\sigma = 0.1$ represents the degree of extended indifference. Indeed, as $\sigma \to 0$, the preference assignment becomes deterministic, remaining probabilistic only when $u_d(\mathbf{x}_i) = u_d(\mathbf{x}_j)$ (indifference). Therefore, we refer to this scenario as modelling \textit{randomness arising from indifference}.

\textbf{Scenario 2} models decision-making under preference uncertainty caused by utility incomparability. For each randomly selected pair $(\mathbf{x}_i, \mathbf{x}_j)$, the individual states a preference by randomly selecting a single utility,  $u_d(\mathbf{x}_j) = \bar{y}_{jd}$, for $d \in \{1, \dots, n_u\}$, with equal probability $p_d = \tfrac{1}{n_u}$. The preference $\mathbf{x}_i \succ \mathbf{x}_j$ is generated with probability
\begin{equation}
    \label{eq:scenario2}
    \Pr(\mathbf{x}_i \succ \mathbf{x}_j) = \sum_{d=1}^{n_u} p_d \, \mathbb{I}_{\{u_d(\mathbf{x}_i) - u_d(\mathbf{x}_j) > 0\}},
\end{equation}
where $\mathbb{I}_{\{\cdot\}}$ is an indicator function equal to $1$ if the condition holds and $0$ otherwise. 

In this framework, randomness arises directly from trade-offs across utilities. An individual's preference can flip between $\mathbf{x}_i \succ \mathbf{x}_j$ and $\mathbf{x}_j \succ \mathbf{x}_i$ across repeated choices if and only if one item outperforms the other on some utility dimensions but underperforms on others. Therefore, we refer to this scenario as modelling \textit{randomness arising from incomparability}. In particular, we consider three variants of this scenario:
\begin{itemize}
    \item \textbf{Scenario 2a} For each item pair $(\mathbf{x}_i,\mathbf{x}_j)$ we generate a single preference observation,  setting the number of underlying utility dimensions to $n_u=2$. These two utilities are instantiated by selecting two output-variables (i.e., two elements of $\bar{{\bf y}}$) from the available datasets (e.g., AM, Jura, \dots) and treating them as the two utility dimensions.
    \item \textbf{Scenario 2b} For each item pair $(\mathbf{x}_i,\mathbf{x}_j)$ we generate three repeated preference observations, and we set $n_u=2$ (as in Scenario 2a). Note that if $\Pr(\mathbf{x}_i \succ \mathbf{x}_j) \in (0,1)$ in \eqref{eq:scenario2}, then the preference direction may differ across the three generated observations (this is exactly the noise due to incomparability).
    \item \textbf{Scenario 2c} For each item pair $(\mathbf{x}_i,\mathbf{x}_j)$ we generate three repeated preference observations, and we set $n_u=3$, instantiated by selecting three target variables from the available datasets and treating them as three distinct utility dimensions.
\end{itemize}

\textbf{Scenario 3} We simulate the SCF $P_{\mathrm{LINW}}(x,A)$ defined in \eqref{eq:LINW} using $F({\bf w})=\mathrm{Dirichlet}({\bf w},2\cdot \mathbf{1})$. By Theorem \ref{th:Dirichlet}, this corresponds to setting $s=2$, yielding an intermediate regime between the limiting behaviours $s\to 0$ and $s\to\infty$. For each item pair $(\mathbf{x}_i,\mathbf{x}_j)$, we generate three repeated preference observations and set $n_u=2$.

\textbf{Scenario 4} We simulate the SCF $P_{CHEB}$ in \eqref{eq:cheb}.  We use  $F({\bf w})=\mathrm{Dirichlet}({\bf w},2\cdot\mathbf{1})$. For each item pair $(\mathbf{x}_i,\mathbf{x}_j)$ we generate three repeated preference observations, and we set $n_u=2$.

We compare the 7~models described previously using two metrics. Let $\hat{p}$ denote the (expected) probability assigned by a model to the preference ${\bf x}_i \succ {\bf x}_j$. We consider:
 \textbf{Logloss}: $-\log(\hat{p})$,
 \textbf{Calibration-error}: $(p-\hat{p})^2$, 
where $p$ is the true probability that ${\bf x}_i \succ {\bf x}_j$ under the selected SCF model. Since the preferences are simulated, this ground-truth probability $p$ is available and can be computed exactly. As incomparability introduces a high level of noise in the preferences, Logloss can be high even if the models perfectly estimate $p$. \\

We consider the four-scenarios discussed previously and for each one perform 10 Monte Carlo runs by generating datasets of the same size in each MC run, $4950$ unique preference-pairs.\footnote{We select $100$ rows for each dataset and generate all the possible pairs. An exception is the AM dataset, which is a smaller dataset leading to $1225$ unique preference-pairs.} We use 80\% of these preferences to train the models and the remaining 20\% for testing.

\begin{figure*}[tp!]
\centering
\begin{minipage}[b]{0.48\textwidth}
    \centering
    \includegraphics[width=3.9cm]{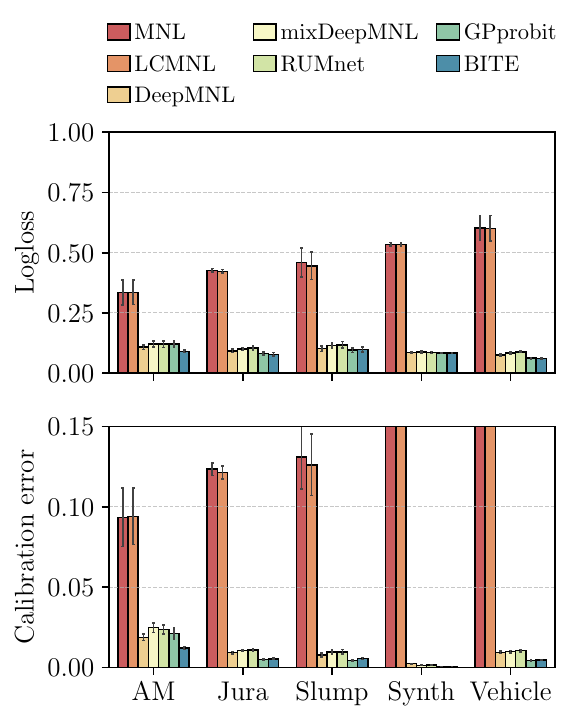}%
    \includegraphics[width=3.9cm]{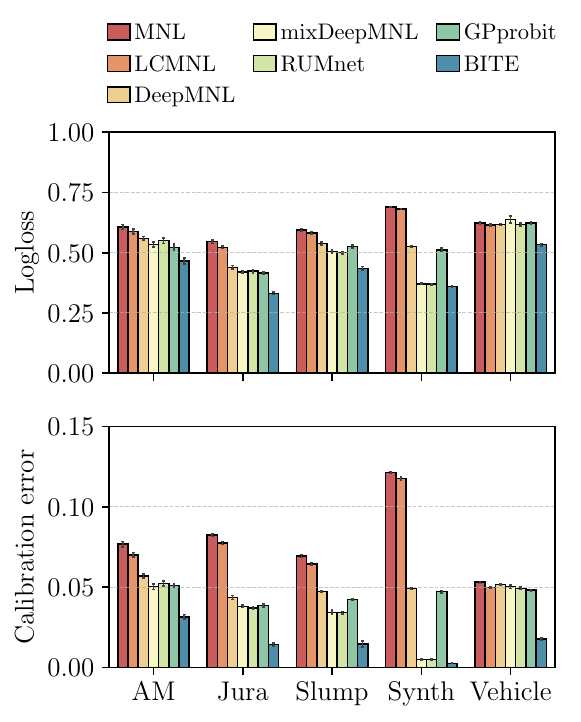}
    \caption*{(a){ Scenario-1 (left) vs.\ Scenario-2a (right)}}
    \label{fig:sub1}
\end{minipage}
\hfill
\begin{minipage}[b]{0.48\textwidth}
    \centering
    \includegraphics[width=3.9cm]{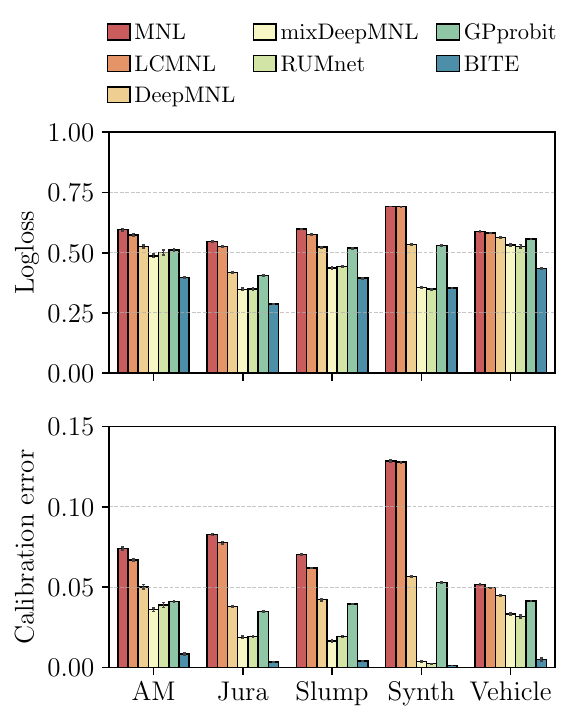}%
    \includegraphics[width=3.9cm]{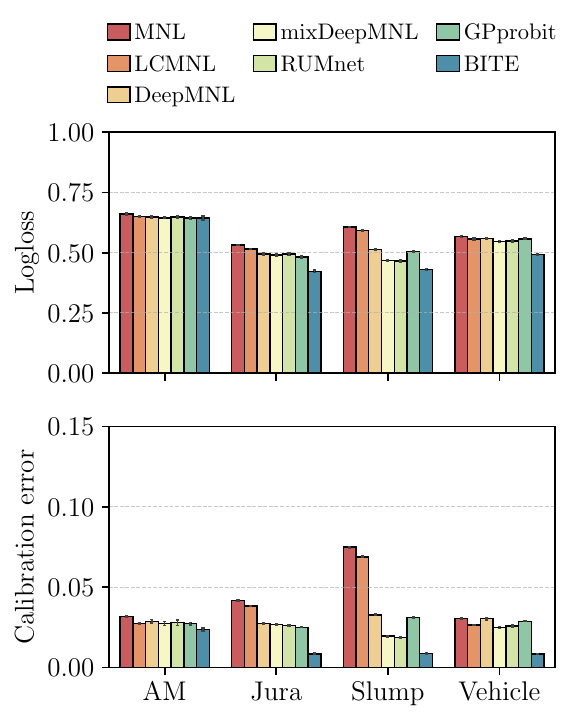}
    \caption*{(b){ Scenario-2b (left) vs.\ Scenario-2c (right)}}
    \label{fig:sub2}
\end{minipage}

\vspace{0.4em}

\begin{minipage}[b]{0.48\textwidth}
    \centering
    \includegraphics[width=3.9cm]{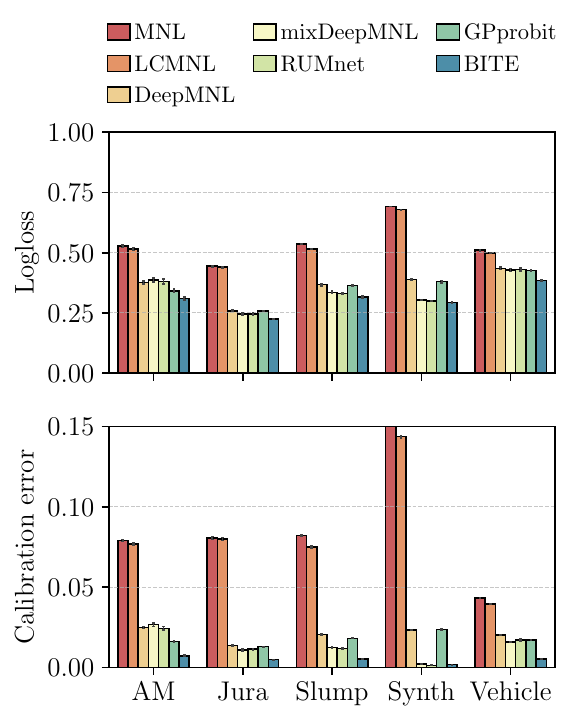}%
    \includegraphics[width=3.9cm]{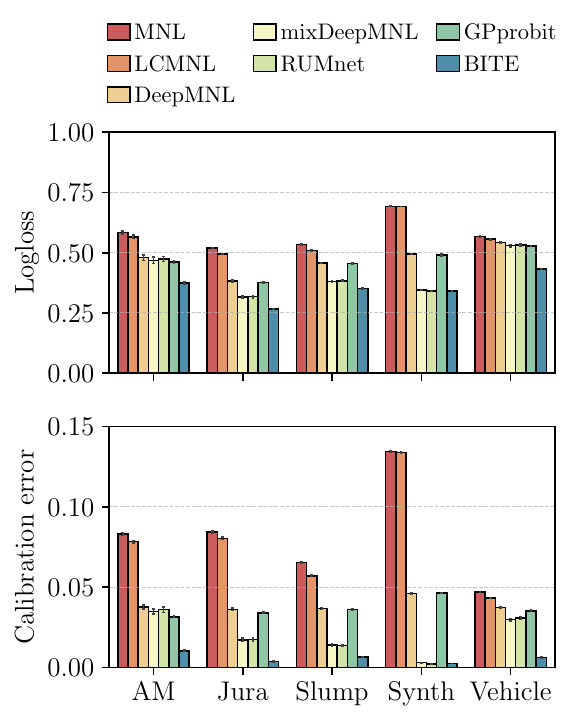}
    \caption*{(c) {Scenario 3 (left) vs. Scenario 4 (right)}}
    \label{fig:sub3}
\end{minipage}
\hfill
\begin{minipage}[b]{0.48\textwidth}
    \centering~\vspace{-0.38cm}
    \includegraphics[width=3.9cm]{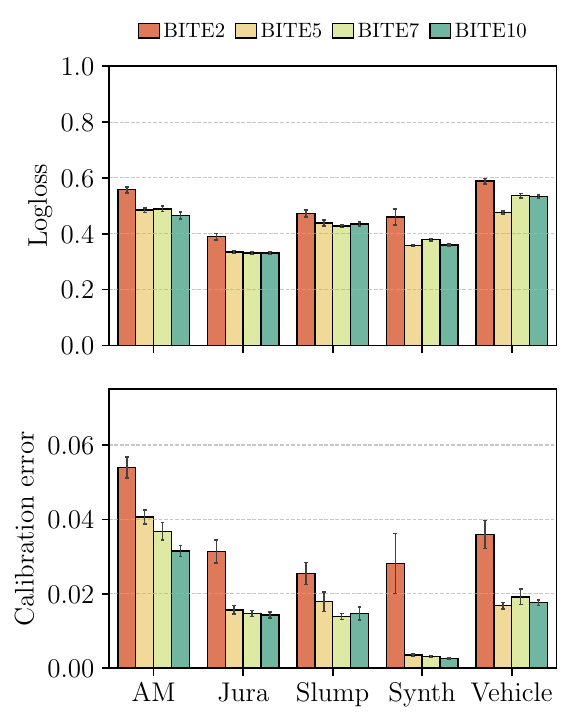}
    \vspace{1.2em} 
    \caption*{(d) {Ablation study ($v=2,5,7,10$)}}
    \label{fig:ablation}
\end{minipage}
\caption{Numerical experiments for Scenarios~1, 2a, 2b, 2c, and 3 are shown in subfigures (a), (b), and (c). In these subfigures, the colored rectangles represent the performance (from left to right) of MNL, LCMNL, DeepMNL, mixDeepMNL, RUMnet, GPprobit and BITE. Subfigure (d) shows the ablation study, where the rectangles represent the performance of BITE2, BITE5, BITE7, and BITE10, with the number indicating the value of $v$. For each rectangle, we use whiskers to indicate the standard deviation around the average performance.}
\label{fig:all_simulations}
\end{figure*}

Figure \ref{fig:all_simulations}-(a, left-column) shows the results for Scenario 1. In Scenario 1, there is only one utility function; therefore, we expect the models \textit{DeepMNL}, \textit{GPprobit}, \textit{mixDeepMNL}, \textit{RUMnet}, and \textit{BITE} to perform similarly (as we are simulating \textit{randomness arising from indifference}). 
Conversely, the linear-utility models (\textit{MNL} and \textit{LCMNL}) are clearly unsuitable for these datasets. 
This shows that the true utility is a nonlinear function of  ${\bf x}$.

Figure \ref{fig:all_simulations}-(a, right-column) shows the results for Scenario 2a. Scenario 2a involves $n_u=2$ multiple utilities and, therefore,  we have \textit{randomness arising from incomparability}. In particular, from the figure, we observe that \textit{DeepMNL}, \textit{GPprobit}, \textit{mixDeepMNL}, \textit{RUMnet} perform worse than BITE. From the calibration error (last plot in the column), we can see that BITE estimates the true preference probability with greater accuracy. 
Finally, the Logloss  shows larger values compared to Scenario 1, this is due to the higher noise due to incomparability. BITE is better also in this metric.

To verify these claims, we increased the dataset size for Scenario 2 by randomly generating each preference three times ($4950 \times 3$ preferences). This provides both training and test sets that are three times larger than the original. Figure \ref{fig:all_simulations}-(b, left-column) reports the results (Scenario 2b). When comparing the calibration error in Figure \ref{fig:all_simulations}-(b, right-column)  and Figure \ref{fig:all_simulations}-(b, left-column), it is evident that BITE is the only model that has improved significantly (its calibration error is practically zero). 
So its error decreases with the increase of the training dataset size. In contrast, the error for the other models remains significantly high or shows no improvement at all.

Scenario 2c  in Figure \ref{fig:all_simulations}-(b, right-column) considers three utilities across the AM, Jura, Slump, and Vehicle datasets (Synth has only two utilities and therefore we excluded it). Here, preferences are generated by uniformly selecting at random one of the competing utilities in trade-off scenarios. BITE outperforms the other models in at least three out of four datasets (the only exception is AM where BITE has a comparable performance).

Figure \ref{fig:all_simulations}-(c, left-column) reports the results for Scenario~3, which models a different SCF (random-linear-weighting) compared to Scenario~2 and, therefore, a different type of \textit{randomness arising from incomparability}. Also in this setting, BITE is clearly better than or comparable to the other models and very close to Oracle. Figure \ref{fig:all_simulations}-(c, right-column) reports the results for Scenario~4, which is the most challenging one due to the nonlinearity present in the SCF (Chebyshev-scalarisation). Also in this case, BITE is by far the best model.

In principle, one would expect mixDeepMNL, RUMnet, and BITE to have similar performance, as they all use an SCF based on mixture models with nonlinear utility functions. Comparing their calibration errors in Scenarios 2a and 2b on the Synth and Vehicle datasets, it is clear that the NN-based models perform worse on higher-dimensional datasets.
This highlights an advantage of using GPs to model utility: GP models represent utility directly, whereas NNs parameterise it with a complex non-linear function of their parameters. Therefore, for NN-based models, it is very difficult to learn the trade-off between utilities in a high-dimensional covariate setting with noise due to incomparability. A similar issue was already noted in \cite{benavoli2023a}.
Additionally, Scenarios 3 and 4 show that BITE's GMM likelihood model is better at learning the SCF under incomparability (see the calibration error on the Vehicle dataset, where BITE achieves a similar calibration error in both cases).

\textit{Ablation study:} BITE has only one main hyperparameter, which is the number of latent terms $v$, which we set to $10$ in the previous simulations. Using Scenario~2a, we compared BITE with $v=2,5,7,10$ to understand the effect of $v$. From Figure \ref{fig:all_simulations}-(d) , focusing on the Calibration-error, it can be observed that increasing $v$ does not decrease performance. This is an advantage of Bayesian methods: they do not overfit, and therefore we can use a high value of $v$ and let the model perform model selection internally.

\subsection{BeerAdvocate Dataset}
To evaluate model performance in real-world settings, we use the \textit{BeerAdvocate} dataset \cite{mcauley2012learning}, a widely used benchmark in multi-criteria preference learning and recommender systems. The dataset comprises  users' reviews for distinct beers. Each review includes user and product metadata, text reviews, and multi-aspect numerical ratings rated on a 1-to-5 scale across five attributes: \textit{appearance}, \textit{aroma}, \textit{palate}, \textit{taste}, and \textit{overall impression}. This dataset is particularly suited for evaluating preference models due to the inherent trade-offs present among the underlying sub-criteria (e.g., strong aroma vs. milder palate).
Additionally, it has been observed, for instance in \cite{schreurs2024predicting}, that the \textit{overall impression} does not necessarily reflect the attributes \textit{appearance}, \textit{aroma}, \textit{palate}, and \textit{taste}, as the user may consider other aspects such as \textit{price}, which are not captured by the dataset. 
This is why the \textit{overall impression} is usually used to state the preference of the user, as it conveys additional information.

We considered all users who provided between 1,000 and 1,200 beer reviews (a total of 68 users) to ensure a similar number of reviews per user. Next, we focused on the text reviews. We used the miniLM model from \cite{xiao-etal-2023-c-pack} to embed each review into a 384-dimensional feature vector, and then applied PCA to reduce the representation to 32 numerical features.\footnote{We tried also 64 features but without substantial difference in performance.} We also included the beer alcohol percentage as an additional feature, so that ${\bf x} \in \mathbb{R}^{33}$. Then, for each user, we used their \textit{overall impression} ratings to generate pairwise preferences by randomly selecting pairs of beers from their reviews and assigning a preference based on these ratings, i.e., ${\bf x}_i \succ {\bf x}_j$ if beer $i$ has a higher \textit{overall impression} than beer $j$. 
We generated a total of 5,000 preferences for training and 5,000 for testing across disjoint sets of beer reviews.

\begin{figure*}[hbt!]
  \centering
   \begin{subfigure}{\linewidth}
    \centering
    \includegraphics[width=0.48\linewidth]{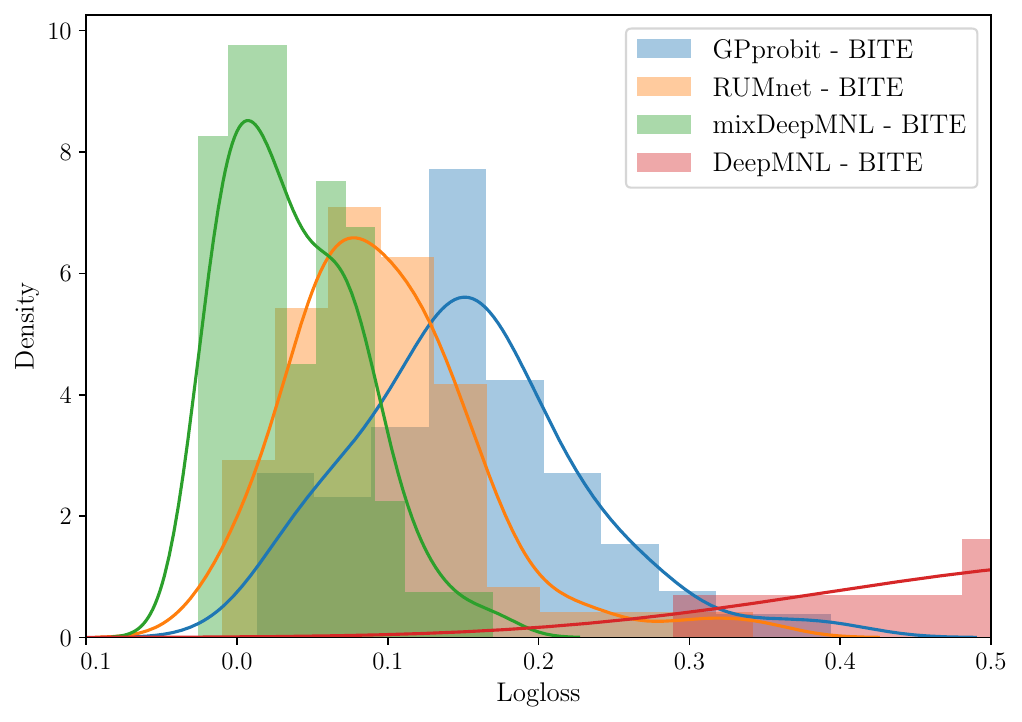}
    \includegraphics[width=0.48\linewidth]{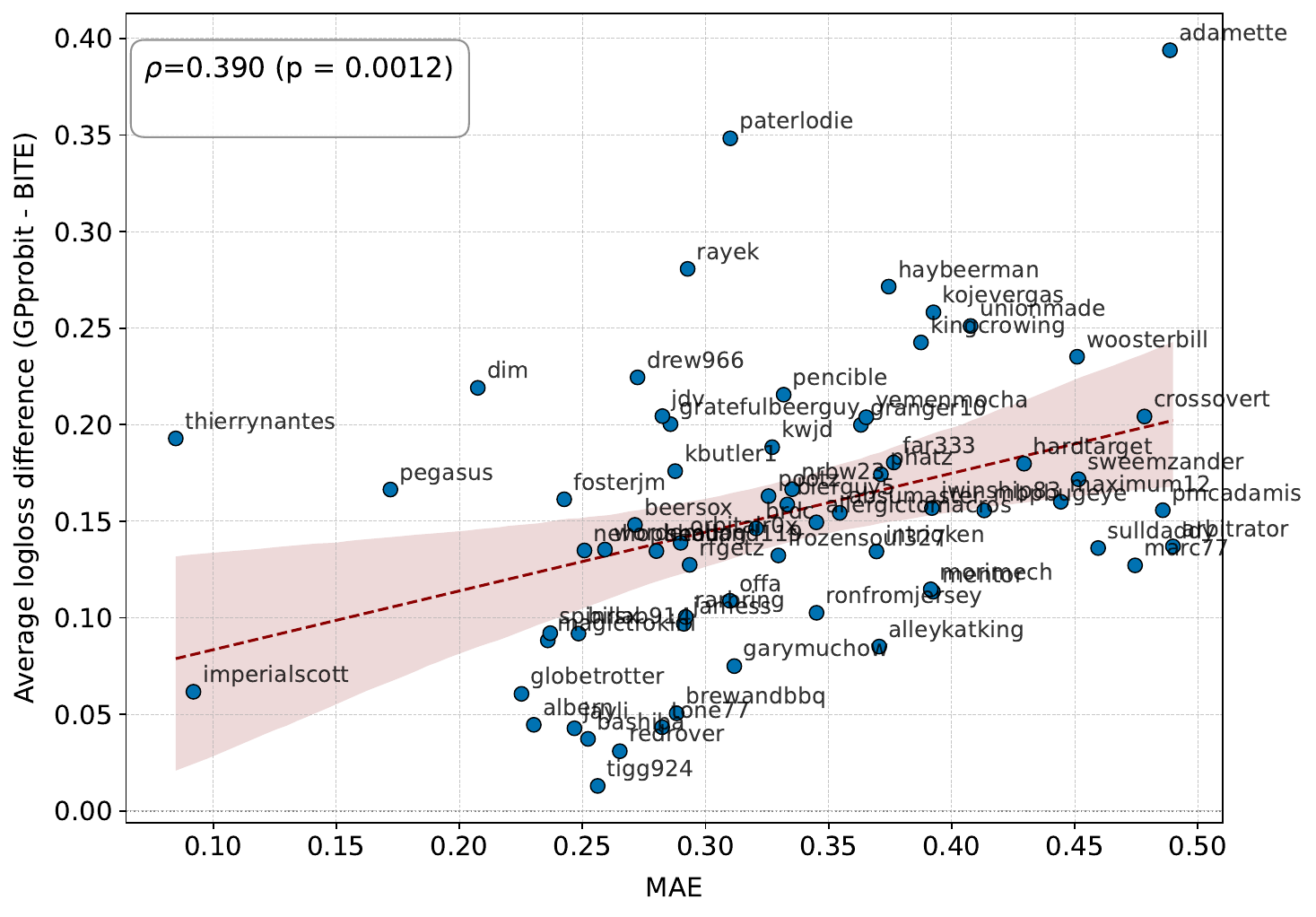}\\
        \includegraphics[width=0.32\linewidth]{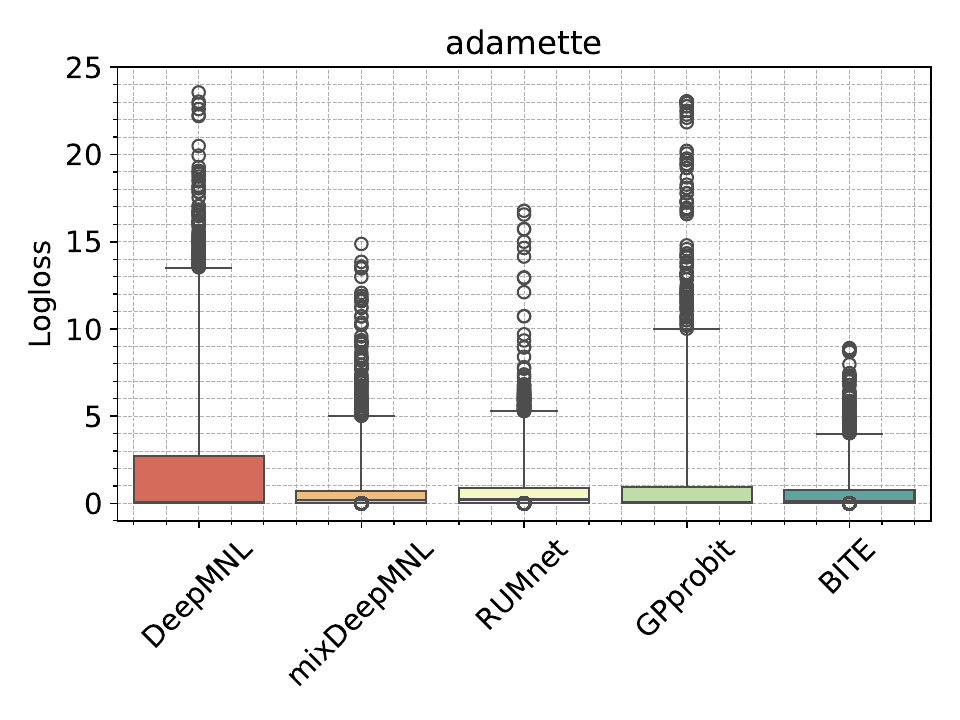}
        \includegraphics[width=0.32\linewidth]{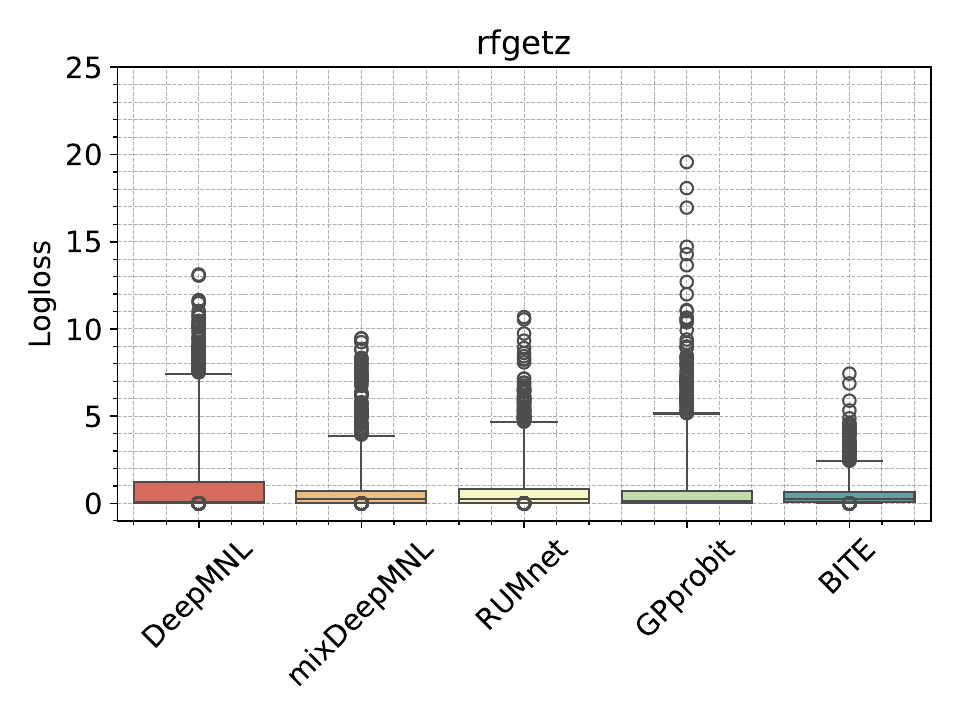}
    \includegraphics[width=0.32\linewidth]{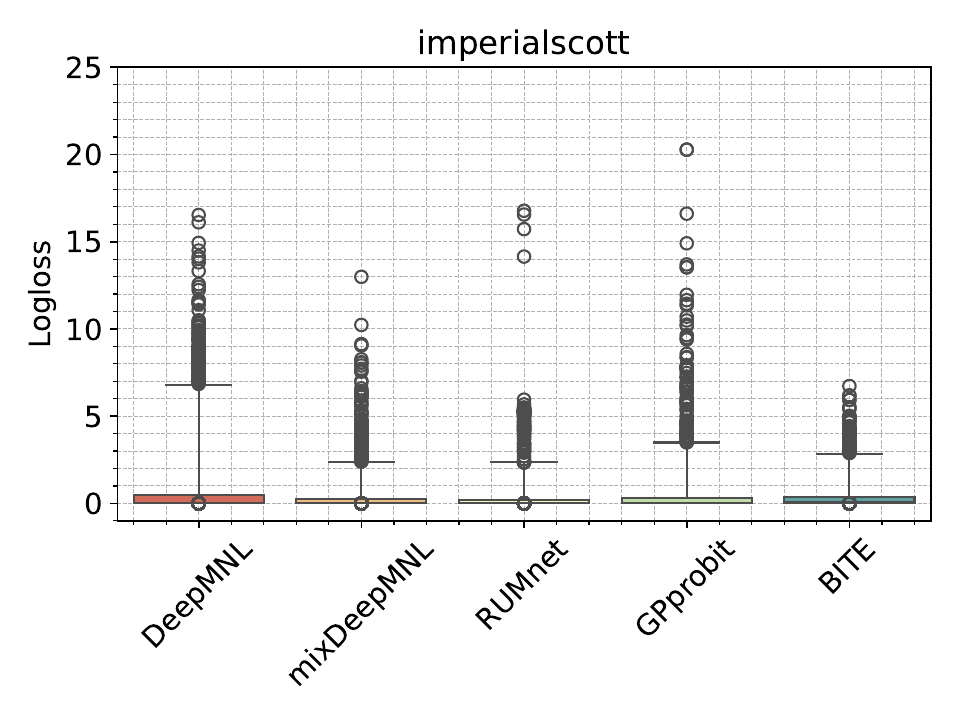}    \\

  \end{subfigure}%
\caption{Top-left: density-plot of the average logloss difference, relative to BITE, across the 68 users for each of the four models (from left to right: mixDeepMNL-BITE,
RUMnet-BITE, GPprobit-BITE
DeepMNL-BITE). Top-right: for the 68 users, decision-tree MAE versus the logloss difference between GPprobit and BITE. Bottom: distribution of test-set logloss for three users.}
    \label{fig:beer1}
\end{figure*}

Figure \ref{fig:beer1} (top-left) shows the density plot of the differences in average test-set logloss (relative to BITE) across the 68 users, for each of the other four  models. The logloss difference is almost always positive for all models; only mixDeepMNL is, for a few users, slightly better than BITE, and even then the logloss difference is very small. Overall, this indicates that BITE outperforms the other models. DeepMNL has the worst performance.
In Figure \ref{fig:beer1}-(bottom-row), for three example users, we report box plots of the logloss for each instance in the test set. We set the whiskers to the 2.5th and 97.5th percentiles to explain  that BITE achieves a better average logloss (Figure \ref{fig:beer1}, top-left), as it exhibits fewer extreme errors. This is consistent with what we showed in the simulations: BITE consistently estimates the probabilities more accurately.

The motivation for introducing BITE is that it can model \textit{randomness due to incomparability}. To verify this claim in this dataset, we trained a decision tree to predict \textit{overall impression} as a function of \textit{appearance}, \textit{aroma}, \textit{palate}, \textit{taste}, and alcohol percentage. If the \textit{overall impression} scores (1–5) were fully explained by these attributes, then preferences generated from \textit{overall impression} should be affected only by \textit{randomness due to indifference}.
To assess this hypothesis, Figure \ref{fig:beer1} (top-right) plots the decision-tree test-set MAE against the difference in average test-set logloss between GPprobit and BITE for the 68 users. From this plot, we can instead observe that MAE and logloss difference are correlated (Spearman’s $\rho\approx 0.39$, $p$-value $\approx0.001$): larger MAE values correspond to larger differences between the logloss of GPprobit and BITE. This suggests that \textit{overall impression} is also determined by other utilities not captured by the sensory attributes considered above and, therefore, in the preference learning task we are dealing with \textit{randomness due to incomparability}.

Finally, for comparison, we report the computational time, in seconds, required to fit each model (including model selection for the NN models) for a single BeerAdvocate user on a laptop equipped with an NVIDIA RTX PRO 3000 Blackwell GPU:
\begin{center}
{\scriptsize
\begin{tabular}{c|c|c|c|c}
DeepMNL& mixDeepMNL & RUMnet  &    GPprobit & BITE  \\
\hline
50& 150& 1290 & 368&  1200    
\end{tabular}
}
\end{center}
which shows that BITE does not have a higher computational cost than sophisticated non-Bayesian neural-network-based models.

\paragraph{Code} Source code for BITE is available at \url{https://github.com/benavoli/BITE/} and uses \textit{gpytorch} \cite{gardner2018gpytorch}. For the implementation of the NN models, we used the code from \url{https://github.com/antoinedesir/RUMnet/}.

\section{Conclusions}
\label{sec:conc}
In this work, we have introduced BITE, Bayesian Inference on Taste Expression, a model for learning regular intransitive stochastic choice functions (SCFs) from forced-choice data. We have shown that BITE can approximate any such SCF arbitrarily well. We then verified through simulation studies that BITE can accurately estimate the true underlying SCF across different data-generating models and that it outperforms state-of-the-art approaches proposed in the literature.
Using a real-world dataset (the BeerAdvocate dataset), we showed that the SCFs of individuals  often violate stochastic transitivity (such violations arise precisely when an individual relies on more than one latent utility criterion when making decisions). As future work, we intend to integrate this model with Bayesian optimisation \cite{gonzalez2017preferential,benavoli2021preferential,benavoli2023d,takeno2023towards,Adachi_etal_2024_LoopExplain} to develop a recommendation system. In addition, we plan to apply BITE to taste-modelling studies beyond the beer domain.

\bibliographystyle{IEEEtran}
\bibliography{biblio}

\begin{thebibliography}{10}
\providecommand{\url}[1]{#1}
\csname url@samestyle\endcsname
\providecommand{\newblock}{\relax}
\providecommand{\bibinfo}[2]{#2}
\providecommand{\BIBentrySTDinterwordspacing}{\spaceskip=0pt\relax}
\providecommand{\BIBentryALTinterwordstretchfactor}{4}
\providecommand{\BIBentryALTinterwordspacing}{\spaceskip=\fontdimen2\font plus
\BIBentryALTinterwordstretchfactor\fontdimen3\font minus
  \fontdimen4\font\relax}
\providecommand{\BIBforeignlanguage}[2]{{%
\expandafter\ifx\csname l@#1\endcsname\relax
\typeout{** WARNING: IEEEtran.bst: No hyphenation pattern has been}%
\typeout{** loaded for the language `#1'. Using the pattern for}%
\typeout{** the default language instead.}%
\else
\language=\csname l@#1\endcsname
\fi
#2}}
\providecommand{\BIBdecl}{\relax}
\BIBdecl

\bibitem{tversky1981framing}
A.~Tversky and D.~Kahneman, ``The framing of decisions and the psychology of
  choice,'' \emph{science}, vol. 211, no. 4481, pp. 453--458, 1981.

\bibitem{luce2012individual}
R.~D. Luce, \emph{{Individual Choice Behavior: A Theoretical Analysis}}.\hskip
  1em plus 0.5em minus 0.4em\relax Wiley, New York, 1959.

\bibitem{plackett1975analysis}
R.~L. Plackett, ``The analysis of permutations,'' \emph{Journal of the Royal
  Statistical Society Series C: Applied Statistics}, vol.~24, no.~2, pp.
  193--202, 1975.

\bibitem{thurstone2017law}
L.~L. Thurstone, ``A law of comparative judgment.'' \emph{Psychological
  Review}, vol.~34, no.~4, pp. 273--286, 7 1927.

\bibitem{luce1956semiorders}
R.~D. Luce, ``Semiorders and a theory of utility discrimination,''
  \emph{Econometrica}, vol.~24, no.~2, pp. 178--191, 1956.

\bibitem{bradley1952rank}
R.~A. Bradley and M.~E. Terry, ``Rank analysis of incomplete block designs: I.
  the method of paired comparisons,'' \emph{Biometrika}, vol.~39, no. 3/4, pp.
  324--345, 1952.

\bibitem{he2024moderate}
J.~He and P.~Natenzon, ``Moderate utility,'' \emph{American Economic Review:
  Insights}, vol.~6, no.~2, pp. 176--195, 2024.

\bibitem{benavoli_2026}
\BIBentryALTinterwordspacing
A.~Benavoli and D.~Azzimonti, ``A tutorial on learning from preferences and
  choices with gaussian processes,'' \emph{Foundations and Trends in Machine
  Learning}, vol.~19, no.~1, pp. 1--120, 2026. [Online]. Available:
  \url{https://arxiv.org/abs/2403.11782}
\BIBentrySTDinterwordspacing

\bibitem{ChuGhahramani_preference2005}
W.~Chu and Z.~Ghahramani, ``{Preference Learning with Gaussian Processes},'' in
  \emph{Proceedings of the 22nd International Conference on Machine Learning},
  ser. ICML ’05.\hskip 1em plus 0.5em minus 0.4em\relax New York, NY, USA:
  Association for Computing Machinery, 2005, p. 137–144.

\bibitem{houlsby2011bayesian}
N.~Houlsby, F.~Husz{\'a}r, Z.~Ghahramani, and M.~Lengyel, ``Bayesian active
  learning for classification and preference learning,'' \emph{arXiv preprint
  arXiv:1112.5745}, 2011.

\bibitem{chau2022learning}
S.~L. Chau, J.~Gonzalez, and D.~Sejdinovic, ``{Learning Inconsistent
  Preferences with Gaussian Processes},'' in \emph{Proceedings of The 25th
  International Conference on Artificial Intelligence and Statistics}, ser.
  Proceedings of Machine Learning Research, G.~Camps-Valls, F.~J.~R. Ruiz, and
  I.~Valera, Eds., vol. 151.\hskip 1em plus 0.5em minus 0.4em\relax PMLR, 2022,
  pp. 2266--2281.

\bibitem{nguyen2021top}
Q.~P. Nguyen, S.~Tay, B.~K.~H. Low, and P.~Jaillet, ``Top-k ranking bayesian
  optimization,'' \emph{Proc. of the AAAI Conf. on Artificial Intelligence},
  vol.~35, pp. 9135--9143, 2021.

\bibitem{benavoli2023a}
A.~Benavoli, D.~Azzimonti, and D.~Piga, ``Learning choice functions with
  gaussian processes,'' in \emph{Proc. of the 39th Conference on Uncertainty in
  AI}, R.~J. Evans and I.~Shpitser, Eds., vol. 216.\hskip 1em plus 0.5em minus
  0.4em\relax PMLR, 2023, pp. 141--151.

\bibitem{bentz2000neural}
Y.~Bentz and D.~Merunka, ``Neural networks and the multinomial logit for brand
  choice modelling,'' \emph{Int. Journal of Research in Marketing}, vol.~17,
  no.~1, pp. 33--52, 2000.

\bibitem{sifringer2020enhancing}
B.~Sifringer, V.~Lurkin, and A.~Alahi, ``Enhancing discrete choice models with
  representation learning,'' \emph{Transportation Research Part B:
  Methodological}, vol. 140, pp. 236--261, 2020.

\bibitem{wang2020theory}
S.~Wang, Q.~Wang, and J.~Zhao, ``Theory-based residual neural networks: A
  synergy of discrete choice models and deep neural networks,''
  \emph{Transportation Research Part B: Methodological}, vol. 141, pp.
  208--225, 2020.

\bibitem{mcauley2012learning}
J.~McAuley, J.~Leskovec, and D.~Jurafsky, ``Learning attitudes and attributes
  from multi-aspect reviews,'' in \emph{Proceedings of the 2012 IEEE 12th
  International Conference on Data Mining (ICDM)}.\hskip 1em plus 0.5em minus
  0.4em\relax IEEE, 2012, pp. 1020--1025.

\bibitem{mcfadden1981econometric}
D.~McFadden, ``Econometric models of probabilistic choice,'' \emph{Structural
  analysis of discrete data with econometric applications}, vol. 198272, 1981.

\bibitem{evren2011multi}
{\"O}.~Evren and E.~A. Ok, ``On the multi-utility representation of preference
  relations,'' \emph{Journal of Mathematical Economics}, vol.~47, no. 4-5, pp.
  554--563, 2011.

\bibitem{Miettinen1998}
K.~Miettinen, \emph{Nonlinear Multiobjective Optimization}.\hskip 1em plus
  0.5em minus 0.4em\relax Boston, MA: Springer US, 1998.

\bibitem{greene2003latent}
W.~H. Greene and D.~A. Hensher, ``A latent class model for discrete choice
  analysis: contrasts with mixed logit,'' \emph{Transportation Research Part B:
  Methodological}, vol.~37, no.~8, pp. 681--698, 2003.

\bibitem{aouad2022representing}
A.~Aouad and A.~D{\'e}sir, ``Representing random utility choice models with
  neural networks,'' \emph{Management Science}, vol.~71, no.~1, pp. 120--140,
  2025.

\bibitem{mcfadden1974}
D.~McFadden, ``The measurement of urban travel demand,'' \emph{Journ. of Public
  Economics}, vol.~3, pp. 303--328, 1974.

\bibitem{yellott1977relationship}
J.~I. Yellott~Jr, ``The relationship between luce's choice axiom, thurstone's
  theory of comparative judgment, and the double exponential distribution,''
  \emph{Journal of Mathematical Psychology}, vol.~15, no.~2, pp. 109--144,
  1977.

\bibitem{gardner2018gpytorch}
J.~R. Gardner, G.~Pleiss, D.~Bindel, K.~Q. Weinberger, and A.~G. Wilson,
  ``Gpytorch: Blackbox matrix-matrix gaussian process inference with gpu
  acceleration,'' in \emph{Advances in Neural Information Processing Systems},
  2018.

\bibitem{mcfadden2000mixed}
D.~McFadden and K.~Train, ``Mixed mnl models for discrete response,''
  \emph{Journal of Applied Econometrics}, vol.~15, no.~5, pp. 447--470, 2000.

\bibitem{schreurs2024predicting}
M.~Schreurs, S.~Piampongsant, M.~Roncoroni, L.~Cool, B.~Herrera-Malaver,
  C.~Vanderaa, F.~A. The{\ss}eling, {\L}.~Kreft, A.~Botzki, P.~Malcorps
  \emph{et~al.}, ``Predicting and improving complex beer flavor through machine
  learning,'' \emph{Nature Communications}, vol.~15, no.~1, p. 2368, 2024.

\bibitem{xiao-etal-2023-c-pack}
S.~Xiao, Z.~Liu, P.~Zhang \emph{et~al.}, ``C-pack: Packaged resources to
  advance general chinese embedding,'' in \emph{Proceedings of the 2023
  Conference on Empirical Methods in Natural Language Processing}, 2023.

\bibitem{gonzalez2017preferential}
J.~Gonz{\'a}lez, Z.~Dai, A.~Damianou, and N.~D. Lawrence, ``Preferential
  {B}ayesian optimization,'' in \emph{Proceedings of the 34th International
  Conference on Machine Learning}, ser. Proceedings of Machine Learning
  Research, D.~Precup and Y.~W. Teh, Eds., vol.~70.\hskip 1em plus 0.5em minus
  0.4em\relax PMLR, 8 2017, pp. 1282--1291.

\bibitem{benavoli2021preferential}
A.~Benavoli, D.~Azzimonti, and D.~Piga, ``Preferential bayesian optimisation
  with skew gaussian processes,'' in \emph{Proc. of the Genetic and
  Evolutionary Computation Conf. Companion}, ser. GECCO '21.\hskip 1em plus
  0.5em minus 0.4em\relax New York, NY, USA: ACM, 2021, pp. 1842--1850.

\bibitem{benavoli2023d}
------, ``Bayesian optimization for choice data,'' in \emph{Proc. of the
  Companion Conference on Genetic and Evolutionary Computation}, ser. GECCO '23
  Companion.\hskip 1em plus 0.5em minus 0.4em\relax New York, NY, USA:
  Association for Computing Machinery, 2023, pp. 2272--2279.

\bibitem{takeno2023towards}
S.~Takeno, M.~Nomura, and M.~Karasuyama, ``Towards practical preferential
  bayesian optimization with skew gaussian processes,'' in \emph{Proc. of the
  40th International Conf. on Machine Learning}, ser. ICML'23.\hskip 1em plus
  0.5em minus 0.4em\relax JMLR, 2023.

\bibitem{Adachi_etal_2024_LoopExplain}
M.~Adachi, B.~Planden, D.~Howey, M.~A.~Osborne, S.~Orbell, N.~Ares, K.~Muandet,
  and S.~Lun~Chau, ``Looping in the human: Collaborative and explainable
  {B}ayesian optimization,'' in \emph{Proc. of The 27th International
  Conference on Artificial Intelligence and Statistics}, ser. Proceedings of
  Machine Learning Research, S.~Dasgupta, S.~Mandt, and Y.~Li, Eds., vol.
  238.\hskip 1em plus 0.5em minus 0.4em\relax PMLR, 5 2024, pp. 505--513.

\bibitem{lo1972finite}
J.~Lo, ``Finite-dimensional sensor orbits and optimal nonlinear filtering,''
  \emph{IEEE Transactions on information theory}, vol.~18, no.~5, pp. 583--588,
  1972.

\end{thebibliography}

\appendix
\small
\section{Proofs}
\label{supp:proofs}

\paragraph{Proof of Theorem \ref{th:Dirichlet}}

Given $d$ utilities ${\bf u}=[u_1,\dots,u_d]^\top$ consider the scalarisation
$\pi_1 u_1+\dots+\pi_d u_d$, then
~{\small $$
\begin{aligned}
&{\bf x} \succ {\bf y} \text{ if } \\
&\pi_1 u_1({\bf x})+\dots+\pi_d u_d({\bf x})>\pi_1 u_1({\bf y})+\dots+\pi_d u_d({\bf y}).
\end{aligned}
$$}

Therefore, we have that
~ {\small
\begin{align}
\nonumber
&P(  {\bf x} \succ {\bf y}  |{\bf u})=\\
\nonumber
& P\big(\pi_1 (u_1({\bf x})-u_1({\bf y}))+\dots+\pi_d (u_d({\bf x})-u_d({\bf y}))>0\big).
\end{align}}

The probability is with respect to the Dirichlet distribution  $F(\boldsymbol{\pi})= \mathrm{Dirichlet}(\boldsymbol{\pi};s\boldsymbol{\theta})$. For $s \to 0$, the Dirichlet distribution converges to an atomic distribution on the vertices of the probability simplex $\sum_{i=1}^d \theta_i \delta_{{\bf e}_i}$ and so
\begin{align}
\nonumber
&P({\bf x},\{{\bf x},{\bf y}\})= \sum_{i=1}^d \theta_i I_{\{{u}_i({\bf x})-{u}_i({\bf y})>0\}}.
\end{align}
For large $s$, we exploit the multivariate Normal approximation of the Dirichlet:
\begin{equation}
\begin{aligned}
&\pi_1 (u_1({\bf x})-u_1({\bf y}))+\dots+\pi_d (u_d({\bf x})-u_d({\bf y}))\\
&\sim N(\theta_1 \Delta {\bf u}_1(x,y)+\dots+\theta_d \Delta {\bf u}_d(x,y),\sigma_{u,x,y}^2)
\end{aligned}
\end{equation}
where $\Delta {\bf u}_i(x,y)=u_i({\bf x})-u_i({\bf y})$ and
$\sigma^2_{u,x,y}$ equals to:
$$
[\Delta {\bf u}_1(x,y),\dots \Delta {\bf u}_d(x,y)]\Sigma  [\Delta {\bf u}_1(x,y),\dots \Delta {\bf u}_d(x,y)]^\top.
$$
Therefore, we have that
{\small
$$
\begin{aligned}
&P\big(\pi_1 (u_1({\bf x})-u_1({\bf y}))+\dots+\pi_d (u_d({\bf x})-u_d({\bf y}))>0\big)
\\
&\approx \Phi\left(\frac{ \theta_1\Delta {\bf u}_1(x,y)+\dots+\theta_d \Delta {\bf u}_d(x,y)}{\sigma_{u,x,y}}\right).
\end{aligned}
$$}

\paragraph{Proof of Proposition \ref{prop:intransitivityWHEEL}}
    Fix three options $\{x,y,z\}$ and a scale $\kappa>0$, and choose utilities realizing the table below, up to the factor $\kappa$:
\begin{center}
\begin{tabular}{r|ccc}
 &    x & y &z\\\hline
$u_1$ & 2 & 1 & 3\\
$u_2$ & 3 & 2  & 1\\
$u_3$ & 1 & 3 & 2\\
\end{tabular}
\end{center}
Since $\mathcal X$ is finite, these values are exactly realizable by each component utility; in particular a neural network $u_i=\mathrm{NN}_i$ can fit three prescribed values, so the construction lies inside the mixDeepMNL class. Let $u_i=\kappa\bar u_i$ then, for any pair, $P_{\mathrm{mix}}(x,\{x,y\})=\tfrac13\sum_{i=1}^{3}\sigma\!\big(\kappa(u_i({\bf x})-u_i({\bf y}))\big)$. As $\kappa\to\infty$, for every $i$ with $u_i({\bf x})\neq u_i({\bf y})$ we have $\sigma(\kappa\,t)\to \mathbb I\{t>0\}$. No ties occur in the table, so
\begin{align*}
\lim_{\kappa\to\infty}P_{\mathrm{mix}}(a,\{a,b\})&=\sum_{i=1}^{3}\tfrac13\,\mathbb I\{u_i(a)-u_i(b)>0\} \\
&=P_{\mathrm{WHEEL}}(a,\{a,b\}).
\end{align*}

Evaluating the limits from the table gives
\begin{align*}
    &P_{\mathrm{mix}}(x,\{x,y\})\to\tfrac23,\quad P_{\mathrm{mix}}(y,\{y,z\})\to\tfrac23, \\
    \quad &P_{\mathrm{mix}}(x,\{x,z\})\to\tfrac13 .
\end{align*}
So $P_{\mathrm{WHEEL}}(x,\{x,y\})>1/2$ and $P_{\mathrm{WHEEL}}(y,\{y,z\})>1/2$ but $P_{\mathrm{WHEEL}}(x,\{x,z\})=1/3$ and so  WHEEL violates weak-transitivity.

Now fix $\varepsilon=\tfrac1{12}$. By the convergence above there is a $\kappa^\star$ such that for all $\kappa>\kappa^\star$ each of the three probabilities lies within $\varepsilon$ of its limit. Then, for $\kappa>\kappa^\star$,
\begin{align*}
&P_{\mathrm{mix}}(x,\{x,y\})>\tfrac23-\varepsilon=\tfrac{7}{12}>\tfrac12,\\
&P_{\mathrm{mix}}(y,\{y,z\})>\tfrac{7}{12}>\tfrac12,
\end{align*}
so the two premises of stochastic transitivity hold, while
\begin{align*}
&P_{\mathrm{mix}}(x,\{x,z\})<\tfrac13+\varepsilon=\tfrac{5}{12} \\
&\tfrac{5}{12}<\tfrac{7}{12}<\min\!\big(P_{\mathrm{mix}}(x,\{x,y\}),\,P_{\mathrm{mix}}(y,\{y,z\})\big).
\end{align*}
The conclusion required by Definition 3 fails, so $P_{\mathrm{mix}}$ violates weak stochastic transitivity.

\paragraph{Proof of Proposition \ref{prop:MNL}}
For regularity, let $A,B \subset \mathcal{X}$ such that $A \subset B$
    and ${\bf x} \in A$ then
    {\small
$$
P({\bf x},B)=\frac{e^{u({\bf x})}}{\sum_{{\bf x}' \in B} e^{u({\bf x}')}}\leq \frac{e^{u({\bf x})}}{\sum_{{\bf x}' \in A} e^{u({\bf x}')}}= P({\bf x},A)
$$ }
For stochastic transitivity, note that
$
P({\bf x},\{{\bf x},{\bf y}\})=\frac{e^{u({\bf x})}}{e^{u({\bf x})}+e^{u({\bf y})}}\geq \frac{1}{2}$,
and  $P({\bf y},\{{\bf y},{\bf z}\})\geq 1/2$,
implies that $u({\bf x})\geq u({\bf y})$ and $u({\bf y})\geq u({\bf z})$. Since
$$
\sigma(a-b) = \frac{e^{a}}{e^{a}+e^{b}}=\frac{1}{1+e^{-(a-b)}}
$$
is monotone increasing in $a-b$, we have that
{\small
$$
\sigma(u({\bf x})-u({\bf z})) > \min\left(\sigma(u({\bf x})-u({\bf y})),\sigma(u({\bf y})-u({\bf z}))\right)
$$
excluded the case where
$u({\bf x})=u({\bf y})=u({\bf z})$.
}

\paragraph{Proof of Proposition \ref{prop:ARUM}}
The probability
$$
P_{RUM}({\bf x},\{{\bf x},{\bf y}\}) = \int_{-\infty}^{u^*({\bf x})-u^*({\bf y})} dG_{\Delta}(\epsilon),
$$
where $G_{\Delta}(\epsilon)$ is the CDF of the difference $\epsilon_x-\epsilon_y$. Because of the symmetry assumption,  if
$P_{RUM}({\bf x},\{{\bf x},{\bf y}\}) \geq 1/2$ then $u^*({\bf x})-u^*({\bf y})\geq 0$. Similarly, we have that if  $P_{RUM}({\bf y},\{{\bf y},{\bf z}\}) \geq 1/2$ then $u^*({\bf y})-u^*({\bf z})\geq 0$.
Therefore, we conclude that
$u^*({\bf x})-u^*({\bf z})\geq u^*({\bf x})-u^*({\bf y})$
and $u^*({\bf x})-u^*({\bf z})\geq u^*({\bf y})-u^*({\bf z})$.
Since $G_{\Delta}$ is a CDF and, therefore,  is  non-decreasing, then
$$
\begin{aligned}
&P_{RUM}({\bf x},\{{\bf x},{\bf y}\})=\int_{-\infty}^{u^*({\bf x})-u^*({\bf z})} dG_{\Delta}(\epsilon) \\
&> \min\left\{P_{RUM}({\bf x},\{{\bf x},{\bf y}\}),P_{RUM}({\bf y},\{{\bf y},{\bf z}\})\right\},
\end{aligned}
$$
excluded the case where
$u({\bf x})=u({\bf y})=u({\bf z})$. This proves stochastic transitivity. About regularity, if ${\bf x} \in A \subset B$, then
$$
\begin{aligned}
&P_{RUM}({\bf x},A) \\
&= \int \left(\prod\limits_{{\bf y} \in A\backslash \{{\bf x}\}} G(u^*({\bf x})+\epsilon_x-u^*({\bf y}))\right) dG(\epsilon_x), \\
 &\geq \int \left(\prod\limits_{{\bf y} \in B\backslash \{{\bf x}\}} G(u^*({\bf x})+\epsilon_x-u^*({\bf y}))\right) dG(\epsilon_x). \\
\end{aligned}
$$

\paragraph{Proof of Theorem \ref{th:universal_representation}}
The set of GMMs is dense in the set of probability distributions on $\mathbb{R}^{r}$ (Borel sigma-algebra) with $r=|\mathcal{X}|$ with respect to the \textit{weak
topology} \cite{lo1972finite}. This means that for any probability distribution $F_*$  on $\mathbb{R}^{r}$
there exists a number of mixtures $v$ and parameters (means and variances) such that  $F_v \xrightarrow{w} F_*$  Thus, for any probability distribution $F_*$ one can always find a GMM that
approximates it arbitrarily closely with respect to a particular metric, the Levy-Prokhorov distance. 

Now we exploit the Portmanteau theorem to prove the convergence of the two SCFs. For a fixed choice set $A \subseteq \mathcal{X}$ and item ${\bf x} \in A$ we define  the choice region $R_A = \{u \in \mathbb{R}^r : u({\bf x}) > u({\bf y}) \, \forall {\bf y} \in A \setminus \{x\}\}$. The boundary of this set consists of union hyperplanes $\partial R_A \subseteq \bigcup_{ {\bf y}  \in A \setminus \{ {\bf x} \}} \{u : u({\bf x}) = u({\bf y})\}$.  By the  condition of Theorem~\ref{th:RT}, $F_*(\partial R_A) = 0$ and so $R_A$ is a continuity set for the measure $F_*$. Therefore, by the Portmanteau Theorem, weak convergence $F_v \xrightarrow{w} F_*$ implies convergence of the measure on all $F_*$-continuity sets:
$ \lim_{v \to \infty} F_v(R_A) = F_*(R_A)$.
 Therefore, for any $\epsilon > 0$, we can select $v$, $\{\tilde{u}_k\}_{k=1}^v$ and variances such that $|P_v({\bf x}, A) - P_*({\bf x}, A)| = |F_v(R_A) - F_*(R_A)| < \epsilon$.

\end{document}